\documentclass[11pt]{article}

\usepackage[preprint]{acl}
\usepackage{times}
\usepackage{latexsym}
\usepackage[T1]{fontenc}
\usepackage[utf8]{inputenc}
\usepackage{microtype}
\usepackage{inconsolata}
\usepackage{graphicx}
\usepackage{amsmath}
\usepackage{amssymb}
\usepackage{booktabs}
\usepackage{array}
\usepackage{float}

\usepackage{fvextra}

\DeclareRobustCommand{\nn}{N/N$-$1}

\title{CoSTA: Conversation State-Aware Routing for Multi-Turn Assistants}

\author{
  \textbf{Bhavyaa Goyal}\thanks{Corresponding authors: \texttt{bhavyaa.goyal@bayer.com}, \texttt{kartikbasavaraj.angadi@bayer.com}} \\
  {\scriptsize Bayer Science and Innovation Pvt.\ Ltd., India}
  \And
  \textbf{Kartik Basavaraj Angadi}\footnotemark[1]{} \\
  {\scriptsize Bayer Science and Innovation Pvt.\ Ltd., India}
  \And
  \textbf{Wiktor Sobanski} \\
  {\scriptsize Bayer Sp.\ z o.o., Poland}
  \AND
  \textbf{Sourav Verma} \\
  {\scriptsize Bayer Science and Innovation Pvt.\ Ltd., India}
  \And
  \textbf{Hooman Sedghamiz} \\
  {\scriptsize Bayer U.S.\ LLC}
  \And
  \textbf{Knarig Arabshian} \\
  {\scriptsize Bayer U.S.\ LLC}
  \AND
  \textbf{Sadegh Mohammadi} \\
  {\scriptsize Bayer AG, Germany}
}

\begin{document}
\raggedbottom
\maketitle

\begin{abstract}
Language-model routing must match model capabilities to task demands that may be unclear from the latest user message in multi-turn conversations. We introduce CoSTA (Conversation State-aware Tier Assignment), which uses a fine-tuned open-weight router to select one of four ordered model tiers before the assistant generates its response. Inputs include the current user message, summaries of earlier turns and tool activity, previously used tool names, and conversation turn count. We label 8,047 enterprise-assistant turns using five language-model judge majority vote and fine-tune 16 open-weight models with Low-Rank Adaptation (LoRA) separately on the latest message alone and on conversation context. In single-run comparisons, conversation context yields higher tier-label accuracy than latest-message-only input for 14 of 16 models. For broader evaluation, we develop a 6,000-example synthetic benchmark generated by an LLM using real enterprise examples to reflect task patterns and complexity, labeled by five-judge majority vote and open-sourced together with five models fine-tuned on it. To assess routing errors and cost jointly, we introduce the bounded, price-scale-invariant Cost-Adjusted Routing Score (CARS). In offline replay against two deployed routers, CoSTA using raw previous-turn input exceeds the untuned production router's tier-label accuracy by 16.7 percentage points, with higher CARS and lower estimated cost.
\end{abstract}

\section{Introduction}
Language models available to an assistant differ in capability and serving cost.
Routing should match each request to a sufficiently capable model while avoiding unnecessary expense.
Prior work studies learned routing to balance response quality and cost \citep{ong-etal-2025,ding-etal-2024,moslem-kelleher-2026}.
Here, we focus on single-call routing before response generation.

In multi-turn conversations, however, the latest message often underspecifies the task.
A follow-up such as ``do the same for the previous year'' cannot be assessed independently of the preceding dialogue and relevant tool results.
Arch-Router incorporates dialogue context to select user-defined routing policies \citep{tran-etal-2025}; our focus is predicting ordered model tiers from conversation and tool state.

We introduce CoSTA (Conversation State-aware Tier Assignment), which assigns each turn to one of four ordered model tiers, \emph{simple}, \emph{medium}, \emph{complex}, or \emph{reasoning}, using only session information available before response generation (Section~\ref{sec:router}).
Our study uses a dataset of 8,047 turns collected from real user interactions with an enterprise assistant and labeled by majority vote among five language-model judges (Section~\ref{sec:data}). We compare context-aware and latest-message-only inputs across eleven generative decoders, ranging from 270 million to 9 billion parameters, and five \emph{decision models}: classifiers whose output heads restrict predictions to the four tiers.
Every model is fine-tuned separately under both input conditions. For additional evaluation, we also construct a 6,000-example synthetic benchmark that we open-source together with five checkpoints fine-tuned on it (Sections~\ref{sec:synthetic} and~\ref{sec:synth-ft}).\footnote{\label{fn:hf}Open-sourced dataset: \url{https://huggingface.co/datasets/bhavyaa12/Conversation_State_Aware_Routing_Dataset}. Open-sourced checkpoints fine-tuned on the synthetic data: Qwen3-4B, \url{https://huggingface.co/bhavyaa12/CoSTA_Qwen3_4b}; Gemma 4 E4B, \url{https://huggingface.co/bhavyaa12/CoSTA_Gemma4_E4B}; Jeff, \url{https://huggingface.co/bhavyaa12/CoSTA_Jeff_4B}; Nemotron Decision 8B, \url{https://huggingface.co/bhavyaa12/CoSTA_Nemotron_8B}; clef-flash, \url{https://huggingface.co/bhavyaa12/CoSTA_Clef_9B}.}

Tier-label accuracy alone does not distinguish the consequences of routing errors.
Under-routing risks inadequate responses, whereas over-routing can incur unnecessary cost.
We therefore introduce the Cost-Adjusted Routing Score (CARS), which weights under-routing most heavily, followed by over-routing and the additional cost of the predicted tier.

Our contributions are:
\begin{enumerate}
  \setlength{\itemsep}{0pt}
  \item \textbf{CoSTA (Conversation State-aware Tier Assignment)}, a context-aware router assigning requests to one of four ordered model tiers in one fine-tuned model call before generation (Section~\ref{sec:router});
  \item \textbf{A 6,000-example synthetic benchmark}, LLM-generated from enterprise task patterns and complexity, using the same schema and five-judge majority-vote labeling, open-sourced together with five models fine-tuned on it\textsuperscript{\ref{fn:hf}} (Sections~\ref{sec:synthetic} and~\ref{sec:synth-ft});
  \item \textbf{A comparison of conversation context and latest-message inputs} across 16 open-weight models, evaluating selected checkpoints at 16-bit, after 4-bit quantization, with raw previous-turn input, and on synthetic data (Section~\ref{sec:experiments});
  \item \textbf{An offline replay} comparing CoSTA with two deployed routers on logged production traffic (Section~\ref{sec:replay});
  \item \textbf{CARS (Cost-Adjusted Routing Score)}, a bounded, price-scale-invariant score penalizing under-routing, over-routing, and additional serving cost (Section~\ref{sec:cars}).
\end{enumerate}
To support reproducibility, the appendices document the input representations, prompts, dataset statistics, training settings, complete result tables, and CARS price mappings.

\section{Related Work}

\paragraph{Routers and cascades.} RouteLLM learns routing between stronger and weaker models from preference data \citep{ong-etal-2025}, Hybrid LLM trains a classifier on quality-gap labels \citep{ding-etal-2024}, and ZeroRouter represents query difficulty and model ability in a universal latent space \citep{yan-etal-2026}.
vLLM Semantic Router combines heuristic and classifier-derived signals through routing rules \citep{liu-etal-2026}, while LiteLLM provides load balancing and fallbacks \citep{berriai-2023}.
Moslem and Kelleher \citeyearpar{moslem-kelleher-2026} organize routing by decision timing, available information, and computation.
Cascades such as FrugalGPT and AutoMix assess generated answers before deciding whether additional model calls are needed \citep{chen-etal-2024,aggarwal-etal-2024}.
CoSTA retains a single routing decision before response generation and evaluates whether conversation history and tool state improve ordered tier prediction over latest-message-only input.

\paragraph{Multi-turn routing and dialogue state.}
GMTRouter models multi-turn user interactions for personalized routing \citep{sun-etal-2026}, while Arch-Router maps dialogue to user-defined routing policies \citep{tran-etal-2025}.
CoSTA predicts the current turn's model tier using information from the current session available before response generation.
Traditional dialogue state tracking represents user goals through slot--value pairs updated across turns \citep{henderson-etal-2014,mrksic-etal-2017,budzianowski-etal-2018}, while recursive summarization compresses dialogue history to support long-term memory \citep{wang-etal-2023}.
CoSTA uses a rolling free-text summary of conversation and tool activity to support tier prediction rather than to populate a predefined task frame.

\paragraph{Ordinal and cost-sensitive evaluation.}
Cost-sensitive classification assigns different penalties to errors \citep{elkan-2001}, ordinal evaluation measures distances between ordered classes \citep{baccianella-etal-2009}, and ordinal regression incorporates class order during training \citep{cao-etal-2020}.
Drawing on these principles, our Cost-Adjusted Routing Score (CARS) combines asymmetric, normalized tier-index penalties with an additional serving-cost penalty relative to the reference tier.
For routing evaluation, RouterBench measures cost and performance using model outputs on established benchmarks \citep{hu-etal-2024-routerbench}.
Our evaluation instead measures tier prediction in multi-turn conversations and tool-use interactions from a deployed enterprise assistant.
\section{CoSTA: Conversation State-aware Tier Assignment}
\label{sec:router}

\subsection{Task}
\label{sec:task}

A \emph{turn} consists of a user message and the assistant's response.
For each target turn $n$, the router predicts a tier
$\hat{y}_n \in \{\text{simple}, \text{medium}, \text{complex}, \text{reasoning}\}$
in a single call before response generation.
Each tier maps to one downstream model.
The tiers are ordered by their intended capability requirements and defined by the work needed to address the request in its conversation context (Table~\ref{tab:tiers}).

\begin{table}[t]
\centering
\small
\begin{tabular}{@{}lp{5.6cm}@{}}
\toprule
\textbf{Tier} & \textbf{Work required} (example) \\
\midrule
simple & greeting, short fact, definition, unit conversion, short translation (``How many milliliters are in 2.5 liters?'') \\
medium & routine drafting, summarization, rewriting, explanation (``Rewrite these meeting notes as a one-page brief.'') \\
complex & multi-part design, planning, or comparison under constraints (``Allocate stock across three warehouses under a budget and a 40\% cap, and compare it with an even split.'') \\
reasoning & proof, derivation, causal or statistical inference, stepwise debugging, non-trivial code (``Explain why this join returns one row per shipment and fix the query.'') \\
\bottomrule
\end{tabular}
\caption{The four ordered model tiers and illustrative tasks.}
\label{tab:tiers}
\end{table}

The reference labels describe the work a turn requires, rather than whether a particular model succeeds on it.
Hybrid LLM and RouteLLM learn routing decisions from model-response quality comparisons or preferences \citep{ding-etal-2024,ong-etal-2025}.
Our labels instead describe task requirements and remain applicable when downstream models change, provided the tier definitions stay fixed.
However, they do not establish the least expensive model capable of answering correctly or guarantee the assigned model's success.

A router \emph{under-routes} when its predicted tier is below the reference tier and \emph{over-routes} when it is above.
These errors indicate a mismatch with the labeled capability requirement; their effects on answer quality depend on the downstream models.

The router uses only information available at the routing decision: the current user message and, depending on the input configuration, earlier user messages, assistant responses, and tool activity.
It excludes the assistant's response to turn $n$, tool outputs produced during turn $n$, and all subsequent turns.

\subsection{Limits of the latest message}
\label{sec:latest}

A user asks which regions have declining revenue, whether price changes are associated with the decline, and what might explain it.
After the assistant reports regression results from a data-analysis tool, the user asks: ``Do the same for the previous year.''
This follow-up's meaning and capability requirements depend on prior context.

Three challenges arise: \emph{inherited difficulty} in short follow-ups; \emph{dependence on tool results}, as in ``which of these is most relevant, and why?''; and \emph{misleading surface form}, such as a long text requiring only spacing corrections.
Context also requires selective use: ``thanks, that works'' does not inherit the preceding task's difficulty.
Appendix~\ref{app:errors} reports these cases' frequencies in the test split.

\subsection{Inputs}
\label{sec:inputs}

The two training inputs use the same target turns and differ only in the fields provided to the router.
\textbf{Latest-only} contains the current user message.
The \textbf{context} also contains a one-to-two-line summary of earlier turns, a one-line summary of earlier tool activity, the names of previously used tools, and the turn count; raw tool payloads are excluded.

Both summaries are generated by GPT-5.4 from turns preceding the target turn and their associated tool activity.
The summarizer sees neither the target turn nor subsequent turns.
The summaries are generated once during the build-up of the dataset for all training, validation, and test examples and stored for reuse across experiments.
No summaries are generated during router evaluation.
Deployment would require maintaining these summaries as the conversation progresses, introducing computation beyond the routing call itself.

For single-turn examples, which constitute approximately half of each split (Table~\ref{tab:composition}), the additional context fields are empty.
The context input therefore provides no information beyond the current message, although its template differs from latest-only.

A third input is used only for evaluation:
\textbf{raw previous-turn input} (\nn) contains the current user message, the previous user message, and the previous assistant response, without tool fields.
It does not require summary generation.

Decision models predict a tier in one forward pass.
Generative decoders produce a short text response that is parsed into a tier label.
Appendix~\ref{app:inputs} provides field definitions and input templates.

\section{Data}
\label{sec:data}

\subsection{Enterprise assistant data}

The primary dataset comes from an internal enterprise assistant serving models from several providers.
Conversations are logged in Langfuse \citep{langfuse-2023}.
In our logs, each conversation forms a \emph{session} comprising \emph{traces}, each containing one user message, its assistant response, and any tool calls made while answering it.
We distinguish three session types: \emph{single-turn chat} contains only a single user message; \emph{multi-turn chat without tools} contains multiple turns and no tool calls; and \emph{multi-turn chat with tools} contains multiple turns and at least one tool call.
Sessions containing file attachments are excluded because their inputs are too large for our fine-tuning setup.
Each single-turn session contributes one example.
For multi-turn sessions, we omit the first turn because it has no preceding context and retain at most three subsequent turns.
All examples from a session remain in the same dataset split.
Summarization and labeling use separate model calls.

\paragraph{Labels.}
Five models from different providers label each example using a shared prompt and the tier definitions in Table~\ref{tab:tiers} \citep{zheng-etal-2023,verga-etal-2024}: GPT-5.4 \citep{openai-2026}, Claude Opus 4.8 \citep{anthropic-2026}, Gemini 3.6 Flash \citep{gemini-2026}, Kimi K3 \citep{moonshot-2026}, and GLM 5.2 \citep{zhipu-2026}.
Each judge receives the raw conversation history up to the target user message, rather than summaries, and labels that message in context.
At least three judges agree on 7,843 examples.
The remaining 213 examples have no three-vote majority.
We resolve ties in favor of the less frequent tiers, because they have fewer examples than medium, which makes up 52.7\% of the labels: at least two reasoning votes give reasoning, otherwise at least two complex votes give complex, otherwise at least two simple votes give simple.
This adds 98 reasoning, 59 complex, and 47 simple examples, adds none to medium, and discards nine rows, retaining 204 of the 213.
The resulting dataset contains 8,047 examples.
All systems are evaluated against these reference labels.
For multi-turn examples, judges have access to fuller history than either router input: latest-only omits history, while context represents it through summaries and metadata.

\paragraph{Composition.}
The 8,047 examples are split 70/15/15 by session (Table~\ref{tab:composition}).
For the \nn{} evaluation, we reconstruct test inputs using the raw previous-turn format.
We exclude 56 multi-turn examples whose preceding turn lacks a completed assistant response, leaving 1,151 examples.
The proprietary source conversations are not released.
Appendix~\ref{app:data} details collection rules, label resolution, and per-category counts.

\begin{table*}[t]
\centering
\small
\setlength{\tabcolsep}{3.8pt}
\begin{tabular}{lrrrrrrrr}
\toprule
\textbf{Set} & \textbf{Simple} & \textbf{Medium} & \textbf{Complex} & \textbf{Reasoning} & \textbf{Single-turn} & \textbf{Multi, no tools} & \textbf{Multi, tools} & \textbf{Total} \\
\midrule
Train & 1,314 & 2,970 & 787 & 562 & 2,844 & 930 & 1,859 & 5,633 \\
Validation & 282 & 636 & 168 & 121 & 608 & 201 & 398 & 1,207 \\
Test (original) & 281 & 638 & 169 & 119 & 611 & 198 & 398 & 1,207 \\
Test (\nn) & 267 & 607 & 164 & 113 & 611 & \multicolumn{2}{c}{540} & 1,151 \\
Synthetic (open source) & 1,500 & 1,500 & 1,500 & 1,500 & 3,000 & 1,500 & 1,500 & 6,000 \\
\bottomrule
\end{tabular}
\caption{Examples by reference tier and source-session type.
Enterprise proportions are 50.5\% single-turn, 16.5\% multi-turn without tools, and 33.0\% multi-turn with tools; 52.7\% have medium labels.
The 540 multi-turn \nn{} examples are not split by tool use.
The synthetic benchmark is open-sourced.}
\label{tab:composition}
\end{table*}

\subsection{Synthetic dataset}
\label{sec:synthetic}

We open-source 6,000 synthetic examples in the enterprise dataset's schema, generated with Claude \citep{anthropic-2026} using real enterprise examples to guide task patterns and complexity.
All organizations, products, people, and figures are fictional.
The same five judges assign majority-vote labels using the example fields as JSON and tier definitions adapted for this benchmark.
The benchmark contains 1,500 examples per difficulty label: 3,000 single-turn, 1,500 multi-turn without tools, and 1,500 multi-turn with tools.
Its tier distribution, topics, and tier definitions differ from those of the enterprise dataset.
Although intended to support external fine-tuning, in the main comparison it is used only for evaluation, with every enterprise-trained model evaluated at 16-bit precision (Section~\ref{sec:synth-results}).
Section~\ref{sec:synth-ft} additionally fine-tunes five models on its training split and scores them on its held-out test split; these checkpoints are open-sourced with the benchmark.\textsuperscript{\ref{fn:hf}}
Appendix~\ref{app:synthetic} provides the tier definitions and dataset card.

\section{Models and Training}
\label{sec:models}

\paragraph{Models.}
We evaluate sixteen candidate models for CoSTA.
The eleven \textbf{generative decoders} predict tiers as text: Gemma 3 270M \citep{gemma-2025}, LFM2.5 350M \citep{liquid-2026}, SmolLM2 360M \citep{benallal-etal-2025}, Qwen3-0.6B, Qwen3-1.7B, and Qwen3-4B \citep{yang-etal-2025}, Qwen3.5-0.8B and Qwen3.5-9B \citep{qwen-2026}, Qwen2.5-1.5B and Qwen2.5-3B \citep{qwen-2024}, and Gemma 4 E4B \citep{gemma-2026}.

The five \textbf{decision models} score tiers directly: Laya-multilingual \citep{laya-2026}, an mmBERT-base encoder \citep{marone-etal-2025} with a classification head; TinyJev-0.6B \citep{tinyjev-2026}, a Qwen3-0.6B-Base backbone with a pointer head over tier options; Jeff, a LoRA adapter on Qwen3-4B-Instruct-2507, which scores labels using their first-token logits; Nemotron 3.5 Decision 8B \citep{nvidia-2026}, hereafter Nemotron Decision 8B, a bidirectional Ministral 3 model that scores options at a readout token; and clef-flash \citep{cloudflare-2026}, a Qwen3.5-9B backbone with a released joint schema head.

An \emph{invalid output} is a decoder response from which no valid tier can be recovered, including an unrecognized label or an incomplete response without a tier prediction.
Invalid outputs count as errors.
Decision models select among the four tiers and cannot produce out-of-set labels.

\paragraph{Protocol.}
Untuned decoders are evaluated on both inputs with zero, one, three, or five in-context examples \citep{brown-etal-2020}, using greedy decoding and at most 256 new tokens.
Few-shot conditions use ten fixed example packs per shot count; decision models are evaluated zero-shot.
Fine-tuning uses LoRA \citep{hu-etal-2022-lora} with $(r, \alpha) \in \{(8,16), (8,32), (16,16), (16,32)\}$ for each input, yielding eight runs per model with a single seed.
Base weights and adapters use 16-bit precision.
Training uses Transformers \citep{wolf-etal-2020}, PEFT \citep{mangrulkar-etal-2022}, and Unsloth \citep{han-etal-2023}.
Validation loss is evaluated after each epoch.
Training stops after two epochs without improvement, and the checkpoint with the lowest validation loss is retained.
For each input and model, we select the setting with the highest validation macro-F1.
Table~\ref{tab:finetune} reports the selected setting; Appendix~\ref{app:results} reports all four.
The selected context adapter is then merged into the base weights, and the merged model is quantized to 4-bit and reevaluated.

\paragraph{Objectives.}
The training split is imbalanced (52.7\% medium, 10.0\% reasoning), so every model is trained with inverse-frequency class weights $w_c = n / (K\, n_c)$ \citep{he-garcia-2009}, with $n = 5{,}633$ rows and $K = 4$ tiers: 1.07 for simple, 0.47 for medium, 1.79 for complex, and 2.51 for reasoning.
A decoder is trained to write a compact JSON object holding the majority tier and a one-sentence reason from the labeling step, and minimizes the class-weighted cross-entropy of these target tokens only; it is optimized with AdamW \citep{loshchilov-hutter-2019} and a linear learning-rate decay after warmup.
A decision model minimizes a class-weighted soft cross-entropy between its four tier scores and the share of the five judge votes for each tier.
The two families therefore differ in their training target as well as in their architecture, and part of the difference between them may come from the target.
All reported metrics are unweighted.
Hyperparameters, the loss, and the stopping rule are in Appendix~\ref{app:training}.

\section{Experiments}
\label{sec:experiments}

We evaluate CoSTA's context input against latest-only routing using accuracy and macro-F1 on the 1,207-example test split unless stated otherwise.
A constant medium prediction achieves 52.9\% accuracy, motivating macro-F1 alongside accuracy.
Fine-tuned results use a single training seed; differences have not been tested for significance.
Appendix~\ref{app:results} provides full grids, per-tier scores, and confusion matrices.

\subsection{Prompting and fine-tuning}
\label{sec:finetune}

\paragraph{Prompting.}
Gemma 4 E4B and Qwen3.5-9B reach approximately 72\% accuracy before fine-tuning (Table~\ref{tab:prompt}).
Jeff and clef-flash reach approximately 60\%, close to Qwen3-4B (61.3\%); Nemotron Decision 8B (51.4\%), Laya-multilingual, and TinyJev-0.6B remain below the majority baseline.
Invalid-output rates reach 42.2\% for Gemma 3 270M and 14.2\% for LFM2.5 350M.
On the same split, the production embedding router scores 27.3\% and the production endpoint 60.8\% (Section~\ref{sec:replay}).

\begin{table}[t]
\centering
\scriptsize
\setlength{\tabcolsep}{3pt}
\renewcommand{\arraystretch}{0.78}
\begin{tabular}{@{}llcc@{}}
\toprule
\textbf{Model} & \textbf{Best cell} & \textbf{Acc. / macro-F1} & \textbf{Invalid} \\
\midrule
Laya-multilingual & context, 0-shot & 26.2 / 0.174$^{\dagger}$ & -- \\
TinyJev-0.6B & context, 0-shot & 29.7 / 0.285$^{\dagger}$ & -- \\
Jeff & context, 0-shot & 60.7 / 0.471 & -- \\
Nemotron Decision 8B & context, 0-shot & 51.4 / 0.532 & -- \\
clef-flash & context, 0-shot & 60.1 / 0.558 & -- \\
\midrule
Gemma 3 270M & latest-only, 3-shot & 17.5 / 0.175 & 42.2 \\
LFM2.5 350M & context, 1-shot & 50.6 / 0.335 & 14.2 \\
SmolLM2 360M & context, 3-shot & 37.5 / 0.266 & 0.1 \\
Qwen3-0.6B & context, 5-shot & 54.1 / 0.400 & 0.0 \\
Qwen3.5-0.8B & context, 5-shot & 53.6 / 0.475 & 0.0 \\
Qwen2.5-1.5B & context, 3-shot & 39.0 / 0.387 & 2.5 \\
Qwen3-1.7B & latest-only, 3-shot & 52.5 / 0.500 & 0.2 \\
Qwen2.5-3B & context, 3-shot & 59.4 / 0.516 & 0.3 \\
Qwen3-4B & latest-only, 1-shot & 61.3 / 0.591 & 0.4 \\
Gemma 4 E4B & context, 3-shot & \textbf{72.0} / 0.671 & 0.0 \\
Qwen3.5-9B & context, 3-shot & 71.9 / \textbf{0.696} & 0.0 \\
\bottomrule
\end{tabular}
\caption{Prompting without fine-tuning: accuracy (\%) / macro-F1 on 1,207 test examples. Decision models appear above the divider, decoders below. Best cell identifies the input and shot count selected on the test split, so these results are descriptive. Invalid denotes invalid outputs (\%; Section~\ref{sec:models}). Bold marks the highest accuracy and the highest macro-F1. $^{\dagger}$The head was not trained for these tiers.}
\label{tab:prompt}
\end{table}

\begin{table*}[t]
\centering
\scriptsize
\setlength{\tabcolsep}{3pt}
\renewcommand{\arraystretch}{0.78}
\begin{tabular}{@{}llcccccc@{}}
\toprule
 & & \multicolumn{2}{c}{\textbf{Context, 16-bit}} & \multicolumn{2}{c}{\textbf{Context, 4-bit}} & \multicolumn{2}{c}{\textbf{Latest-only, 16-bit}} \\
\cmidrule(lr){3-4} \cmidrule(lr){5-6} \cmidrule(lr){7-8}
\textbf{Model} & \textbf{LoRA} & \textbf{Acc. / F1} & \textbf{Invalid} & \textbf{Acc. / F1} & \textbf{Invalid} & \textbf{Acc. / F1} & \textbf{Invalid} \\
\midrule
Laya-multilingual & r16 $\alpha$32 & 67.9 / 0.620 & 0.0 & 51.6 / 0.483 & 0.0 & \textbf{70.2} / 0.628 & 0.0 \\
TinyJev-0.6B & r16 $\alpha$32 & \textbf{82.1} / 0.794 & 0.0 & 76.1 / 0.727 & 0.0 & 78.9 / 0.763 & 0.0 \\
Jeff & r16 $\alpha$32 & \textbf{85.4} / 0.831 & 0.0 & 61.8 / 0.616 & 0.0 & 81.7 / 0.790 & 0.0 \\
Nemotron Decision 8B & r8 $\alpha$16 & \textbf{85.7} / 0.843 & 0.0 & 84.6 / 0.829 & 0.0 & 81.9 / 0.795 & 0.0 \\
clef-flash & r8 $\alpha$16 & \textbf{87.9} / \textbf{0.862} & 0.0 & 86.9 / 0.849 & 0.0 & 85.2 / 0.826 & 0.0 \\
\midrule
Gemma 3 270M & r16 $\alpha$16 & \textbf{76.0} / 0.707 & 0.0 & 41.1 / 0.359 & 15.7 & 74.9 / 0.707 & 0.0 \\
LFM2.5 350M & r8 $\alpha$16 & \textbf{74.7} / 0.726 & 0.0 & 72.0 / 0.680 & 3.5 & 74.4 / 0.715 & 0.0 \\
SmolLM2 360M & r8 $\alpha$32 & \textbf{74.5} / 0.712 & 0.0 & 72.9 / 0.685 & 0.1 & 74.4 / 0.687 & 0.0 \\
Qwen3-0.6B & r16 $\alpha$16 & 76.8 / 0.727 & 0.5 & 68.4 / 0.663 & 0.5 & \textbf{77.5} / 0.747 & 0.6 \\
Qwen3.5-0.8B & r16 $\alpha$16 & \textbf{80.3} / 0.763 & 0.0 & 73.7 / 0.685 & 0.0 & 78.4 / 0.723 & 0.0 \\
Qwen2.5-1.5B & r16 $\alpha$16 & \textbf{76.8} / 0.719 & 0.6 & 77.2 / 0.744 & 0.6 & 75.8 / 0.710 & 0.6 \\
Qwen3-1.7B & r8 $\alpha$16 & \textbf{81.5} / 0.790 & 0.6 & 78.2 / 0.748 & 0.6 & 79.0 / 0.752 & 0.6 \\
Qwen2.5-3B & r8 $\alpha$32 & \textbf{82.4} / 0.799 & 0.7 & 82.2 / 0.789 & 0.7 & 79.0 / 0.753 & 0.7 \\
Qwen3-4B & r16 $\alpha$32 & \textbf{84.8} / 0.820 & 0.6 & 84.1 / 0.821 & 0.6 & 81.9 / 0.795 & 0.6 \\
Gemma 4 E4B & r16 $\alpha$16 & \textbf{88.0} / 0.860 & 0.0 & 84.8 / 0.817 & 0.0 & 83.8 / 0.811 & 0.0 \\
Qwen3.5-9B & r16 $\alpha$16 & \textbf{86.9} / 0.848 & 0.0 & 84.7 / 0.822 & 0.0 & 84.7 / 0.817 & 0.0 \\
\bottomrule
\end{tabular}
\caption{CoSTA (context) versus latest-only fine-tuning on 1,207 test examples: accuracy (\%) / macro-F1. The 4-bit columns evaluate quantized context checkpoints. Invalid denotes invalid outputs (\%). Bold marks the higher 16-bit accuracy per model, the highest 4-bit accuracy, and the highest context macro-F1 at each precision. Appendix~\ref{app:results} provides LoRA settings.}
\label{tab:finetune}
\end{table*}

\paragraph{Effect of fine-tuning.}
Every fine-tuned context checkpoint exceeds its model's reported prompting accuracy; the smallest gain is 15.0 percentage points for Qwen3.5-9B.
Across both 16-bit inputs, invalid-output rates are at most 0.7\%, yielding valid tiers for at least 99.3\% of examples.
Gemma 4 E4B achieves the highest accuracy (88.0\%), while clef-flash achieves the highest macro-F1 (0.862).

\paragraph{Effect of context.}
CoSTA's context input improves 16-bit accuracy over latest-only for 14 of 16 models (Table~\ref{tab:finetune}).
Ten gains range from 1.9 to 4.2 percentage points; four are smaller: Gemma 3 270M ($+$1.1), Qwen2.5-1.5B ($+$1.0), LFM2.5 350M ($+$0.3), and SmolLM2 360M ($+$0.1).
Latest-only performs better for Laya-multilingual ($+$2.3) and Qwen3-0.6B ($+$0.7).
Repeated seeds would be needed to assess the stability of these differences.
Table~\ref{tab:turnwise} reports accuracy by session type.
Context is higher for 11 models on single-turn examples, where no history is added; these gains cannot be attributed to additional inference-time information.
The largest latest-only advantage is 2.5 points (Qwen3-0.6B).
On multi-turn examples with tools, the reported context scores are higher for 15 models, by 0.2--8.8 points; Laya-multilingual is 3.3 points lower.
Without tools, context is higher for 12 models, tied for Qwen3.5-0.8B, and lower for Laya-multilingual, Jeff, and Gemma 3 270M.
Appendix~\ref{app:results} reports macro-F1 by session type and the 4-bit comparison.

\begin{table*}[t]
\centering
\scriptsize
\setlength{\tabcolsep}{3.2pt}
\renewcommand{\arraystretch}{0.78}
\begin{tabular}{@{}lccc@{\hspace{1.2em}}ccc@{}}
\toprule
 & \multicolumn{3}{c}{\textbf{Context}} & \multicolumn{3}{c}{\textbf{Latest-only}} \\
\cmidrule(lr){2-4} \cmidrule(lr){5-7}
\textbf{Model} & \textbf{Single} & \textbf{No tools} & \textbf{Tools} & \textbf{Single} & \textbf{No tools} & \textbf{Tools} \\
\midrule
Laya-multilingual & 73.8 & 66.2 & 59.5 & 74.0 & 73.2 & 62.8 \\
TinyJev-0.6B & 85.1 & 81.8 & 77.6 & 82.8 & 80.8 & 71.9 \\
Jeff & 90.0 & 81.3 & 80.4 & 85.4 & 82.8 & 75.4 \\
Nemotron Decision 8B & 86.3 & 87.4 & 83.9 & 83.1 & 85.4 & 78.4 \\
clef-flash & 89.5 & 89.4 & 84.7 & 89.4 & 84.3 & 78.9 \\
\midrule
Gemma 3 270M & 80.0 & 74.2 & 70.6 & 79.0 & 76.8 & 67.6 \\
LFM2.5 350M & 77.2 & 76.8 & 69.8 & 79.4 & 74.8 & 66.6 \\
SmolLM2 360M & 75.8 & 78.3 & 70.6 & 78.2 & 75.2 & 68.1 \\
Qwen3-0.6B & 79.2 & 82.2 & 70.3 & 81.7 & 79.7 & 70.1 \\
Qwen3.5-0.8B & 82.7 & 84.3 & 74.6 & 82.3 & 84.3 & 69.3 \\
Qwen2.5-1.5B & 78.7 & 80.2 & 72.1 & 78.0 & 79.7 & 70.6 \\
Qwen3-1.7B & 84.0 & 85.3 & 75.9 & 84.5 & 80.7 & 69.8 \\
Qwen2.5-3B & 86.3 & 83.2 & 76.1 & 83.1 & 80.2 & 72.1 \\
Qwen3-4B & 85.3 & 86.8 & 82.9 & 85.1 & 79.2 & 78.4 \\
Gemma 4 E4B & 89.0 & 89.4 & 85.7 & 88.0 & 84.9 & 76.9 \\
Qwen3.5-9B & 88.2 & 87.9 & 84.4 & 87.9 & 84.9 & 79.7 \\
\bottomrule
\end{tabular}
\caption{CoSTA (context) versus latest-only fine-tuning: 16-bit accuracy (\%) by source-session type---single-turn (611 examples), multi-turn without tools (198), and multi-turn with tools (398). Definitions appear in Section~\ref{sec:data}.}
\label{tab:turnwise}
\end{table*}

\paragraph{Effect of 4-bit quantization.}
Quantizing the context checkpoints changes accuracy by at most 3.3 percentage points for ten models; Qwen2.5-1.5B gains 0.4.
Larger losses occur for TinyJev-0.6B ($-$6.0), Qwen3.5-0.8B ($-$6.6), Qwen3-0.6B ($-$8.4), Laya-multilingual ($-$16.3), Jeff ($-$23.6), and Gemma 3 270M ($-$34.9).
clef-flash loses 1.0 point and remains the most accurate quantized model (86.9\%).
Jeff and Qwen3-4B use different Qwen3-4B checkpoints and readouts; their respective losses of 23.6 and 0.7 points therefore do not isolate the effect of readout.

\paragraph{Invalid outputs and the Gemma models.}
Invalid outputs reappear after quantization for some smaller decoders.
Gemma 3 270M rises from 0.0\% to 15.7\%, and LFM2.5 350M from 0.0\% to 3.5\%.
Gemma 3 270M's 15.7\% invalid-output rate cannot fully explain its 34.9-point accuracy loss.
It also scores lowest on the previous-turn and synthetic tests (Tables~\ref{tab:robust} and~\ref{tab:synthmain}).
Gemma 4 E4B achieves the highest original-test accuracy, produces no invalid outputs at either precision, and loses 3.2 points after quantization.
Its synthetic accuracy is 58.0\%, compared with 73.5\% for Qwen3-4B.

\subsection{Previous-turn input}
\label{sec:prev}

\begin{table}[t]
\centering
\small
\setlength{\tabcolsep}{3pt}
\begin{tabular}{@{}lc@{\hspace{1.5em}}lc@{}}
\toprule
\textbf{Model} & \textbf{Acc.} & \textbf{Model} & \textbf{Acc.} \\
\midrule
Laya-multilingual & 42.3 & Qwen3-0.6B & 70.6 \\
TinyJev-0.6B & 64.7 & Qwen3.5-0.8B & 55.6 \\
Jeff & 77.8 & Qwen2.5-1.5B & 66.0 \\
Nemotron Decision 8B & 82.4 & Qwen3-1.7B & 73.1 \\
clef-flash & 71.4 & Qwen2.5-3B & 76.4 \\
Gemma 3 270M & 28.6 & Qwen3-4B & 77.1 \\
LFM2.5 350M & 59.9 & Gemma 4 E4B & 81.2 \\
SmolLM2 360M & 56.5 & Qwen3.5-9B & \textbf{82.5} \\
\bottomrule
\end{tabular}
\caption{Accuracy (\%) of context-trained CoSTA checkpoints on the 1,151-example raw previous-turn (\nn) test. Inputs contain the current message and previous user--assistant exchange, without summaries or tool fields. Bold marks the highest score. Macro-F1 of the decision models appears in Appendix~\ref{app:results}.}
\label{tab:robust}
\end{table}

The context checkpoints were trained on summaries.
Table~\ref{tab:robust} evaluates them with raw previous-turn input and no tool fields.
The tests share conversations but differ in row coverage, so their overall accuracy differences do not isolate the input change.
All scores are below the corresponding original-test accuracies; Qwen3.5-9B (82.5\%), Nemotron Decision 8B (82.4\%), and Gemma 4 E4B (81.2\%) are highest.
On the same 1,151 examples, Jeff falls from 85.6\% to 77.8\% and clef-flash from 88.0\% to 71.4\%.
Single-turn rows, whose content is unchanged, also drop: Jeff from 90.0\% to 86.3\% and clef-flash from 89.5\% to 76.4\%, indicating sensitivity to input formatting (Table~\ref{tab:samerow} in Appendix~\ref{app:results}).
Training on raw turns could address this mismatch but remains untested.

\subsection{Synthetic transfer}
\label{sec:synth-results}

Table~\ref{tab:synthmain} evaluates all sixteen context checkpoints at 16-bit on the synthetic benchmark, which was not used to train these checkpoints.

\begin{table}[t]
\centering
\small
\setlength{\tabcolsep}{4pt}
\begin{tabular}{@{}lc@{\hspace{1.5em}}lc@{}}
\toprule
\textbf{Model} & \textbf{Acc.} & \textbf{Model} & \textbf{Acc.} \\
\midrule
Laya-multilingual & 38.6 & Qwen3-0.6B & 62.9 \\
TinyJev-0.6B & 48.9 & Qwen3.5-0.8B & 56.1 \\
Jeff & 53.6 & Qwen2.5-1.5B & 49.5 \\
Nemotron Decision 8B & 54.8 & Qwen3-1.7B & 55.4 \\
clef-flash & 54.6 & Qwen2.5-3B & 52.9 \\
Gemma 3 270M & 30.2 & Qwen3-4B & \textbf{73.5} \\
LFM2.5 350M & 46.7 & Gemma 4 E4B & 58.0 \\
SmolLM2 360M & 49.4 & Qwen3.5-9B & 68.8 \\
\bottomrule
\end{tabular}
\caption{Accuracy (\%) of 16-bit context-trained CoSTA checkpoints on 6,000 synthetic examples not used in their training. Bold marks the highest score. Macro-F1 appears in Appendix~\ref{app:results}.}
\label{tab:synthmain}
\end{table}

Mean accuracy across models falls from 80.7\% on the enterprise test to 53.4\% on the synthetic benchmark (mean macro-F1 0.517).
The benchmark differs in topics, tier distribution, and annotation: the same five judges use different tier definitions and structured fields instead of raw history.
Decoders also receive these definitions in their evaluation prompts (Appendix~\ref{app:synthetic}).
The drop cannot therefore be attributed to any single difference.
All models exceed the balanced benchmark's 25\% constant-tier baseline, including Gemma 3 270M (30.2\%).
Qwen3-4B (73.5\%) and Qwen3.5-9B (68.8\%) perform best.
The five decision models (Table~\ref{tab:synthtier}) have their highest tier F1 on complex (0.48--0.68), and their medium F1 is at most 0.48, despite medium dominating the training data.

\subsection{Fine-tuning on the synthetic set}
\label{sec:synth-ft}

We also fine-tune five models on the synthetic set with the context input: Qwen3-4B, Gemma 4 E4B, Jeff, Nemotron Decision 8B, and clef-flash, each from its public base weights.\textsuperscript{\ref{fn:hf}}
Training uses LoRA with rank 16, $\alpha = 32$, learning rate $10^{-4}$, and three epochs, and keeps the epoch with the lowest validation loss, except for Nemotron Decision 8B, whose checkpoint is the one with the highest validation accuracy.
The 6,000 rows are split into 4,192 training, 908 validation, and 900 held-out test rows; the 1,207-example enterprise test is not used.
Table~\ref{tab:synthft} reports the results.
All five models learn the task well, reaching 86--90\% accuracy on the held-out test at both 16-bit and 4-bit, with no invalid outputs on any split.
We open-source these checkpoints together with the dataset.

\begin{table}[t]
\centering
\scriptsize
\setlength{\tabcolsep}{3pt}
\begin{tabular}{@{}lcc@{}}
\toprule
\textbf{Model} & \textbf{Test, 16-bit} & \textbf{Test, 4-bit} \\
\midrule
Qwen3-4B & 86.2 / 0.861 & 88.3 / 0.882 \\
Gemma 4 E4B & 87.9 / 0.878 & 89.9 / 0.899 \\
Jeff & 90.1 / 0.901 & 89.9 / 0.898 \\
Nemotron Decision 8B & 88.7 / 0.887 & 88.9 / 0.889 \\
clef-flash & 90.3 / 0.903 & 89.6 / 0.896 \\
\bottomrule
\end{tabular}
\caption{Models fine-tuned on the synthetic training split (context input): accuracy (\%) / macro-F1 on the 900-row held-out test split, at 16-bit and after 4-bit quantization.}
\label{tab:synthft}
\end{table}

\section{Offline Replay and Cost}
\label{sec:replay}

\subsection{Setting}

We replay the 1,151 examples of the \nn{} test offline without generating answers; costs are estimated from list prices.
Both production routers read only the latest message.
On the original 1,207-example test, the embedding router \citep{tulkens-vandongen-2024} scores 27.3\% accuracy and 0.278 macro-F1; the untuned clef-flash production endpoint scores 60.8\% and 0.559.
We compare these routers with CoSTA (Jeff), our implementation using Jeff's 16-bit context-trained checkpoint.
We use Jeff because its 4B backbone needs less memory to host than the 8B and 9B backbones of Nemotron Decision 8B and clef-flash; it is not the most accurate checkpoint on either input (Tables~\ref{tab:finetune} and~\ref{tab:robust}).
During replay, CoSTA (Jeff) receives the current user message and the raw previous user-assistant exchange, without summaries or tool fields.
Because this comparison changes the model, its training, and its input, it does not isolate the contribution of conversation context.
The replay evaluates this implementation with raw previous-turn context rather than the summary-based input used during training.

\subsection{Cost-Adjusted Routing Score}
\label{sec:cars}

With tiers indexed from simple $=0$ to reasoning $=3$, reference index $g$, and predicted index $p$, the score for example $i$ is
\begin{equation}
\mathrm{CARS}_i = 1 - 0.5\,u_i - 0.4\,o_i - 0.1\,c_i,
\end{equation}
where $u_i = \max(0,g-p)/3$, $o_i = \max(0,p-g)/3$, and
\begin{equation}
c_i = \min\!\left(1,
\frac{\max(0,\,C(p)-C(g))}{C_{\max}-C_{\min}}
\right).
\end{equation}

CARS averages these scores.
Estimated downstream serving cost is $C = (T_{\mathrm{in}}\,\pi_{\mathrm{in}} + T_{\mathrm{out}}\,\pi_{\mathrm{out}})/10^6$, where $\pi_{\mathrm{in}}$ and $\pi_{\mathrm{out}}$ are list prices per million tokens.
Input length $T_{\mathrm{in}}$ uses \texttt{cl100k\_base} tokens \citep{openai-2023}.
For every example and router, $T_{\mathrm{out}}=32{,}000$ is an assumed output budget, not measured output length.
$C_{\max}$ and $C_{\min}$ are the highest and lowest tier costs for that example.

The weights are 0.5 for under-routing, 0.4 for over-routing, and 0.1 for excess cost.
Scores lie in $[0.5,1]$, with exact predictions scoring 1.
Under-routing receives no cost-saving bonus.
Multiplying all prices by a positive constant leaves CARS unchanged.
We use one strictly increasing tier-price mapping and exclude router inference costs.
Appendix~\ref{app:cars} provides models, prices, and a worked example.

\subsection{Results}

\begin{table}[t]
\centering
\small
\setlength{\tabcolsep}{4pt}
\begin{tabular}{@{}lccc@{}}
\toprule
 & \textbf{Embedding} & \textbf{Endpoint} & \textbf{CoSTA(Jeff)} \\
\midrule
Accuracy (\%) & 27.2 & 61.1 & \textbf{77.8} \\
CARS & 0.821 & 0.926 & \textbf{0.954} \\
\$ / 1k requests & 417.39 & 205.29 & \textbf{180.31} \\
\bottomrule
\end{tabular}
\caption{Offline replay on 1,151 examples: two production routers and CoSTA using Jeff's 16-bit context-trained checkpoint with raw previous-turn input. Costs estimate downstream inference only, using list prices and a fixed 32,000-output-token budget per request.}
\label{tab:replay}
\end{table}

CoSTA (Jeff) exceeds endpoint accuracy by 16.7 percentage points, with CARS 0.954 versus 0.926 (Table~\ref{tab:replay}).
Estimated cost is 12.2\% below the endpoint and 56.8\% below the embedding router.
It ranks first among these three routers on all three metrics.
CARS evaluates tier errors and estimated spend, not answer quality.

\subsection{Answer quality}
\label{sec:quality}

\begin{figure}[t]
\centering
\includegraphics[width=\columnwidth]{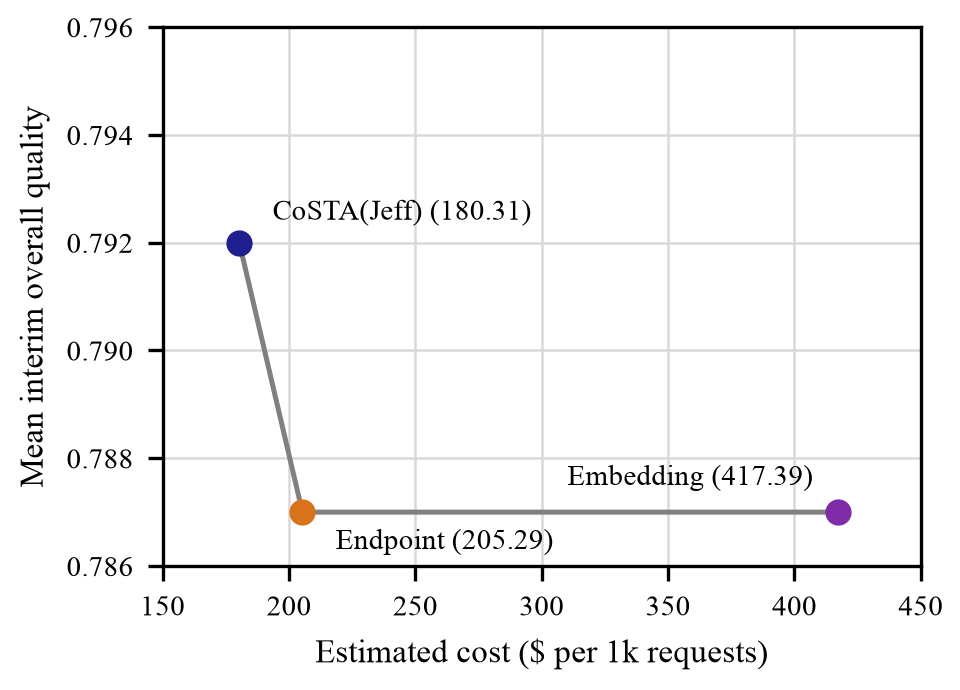}
\caption{Interim mean answer quality versus estimated downstream cost on the \nn{} set (Section~\ref{sec:quality}). Quality scores cover 237 examples for the model2vec embedding router and 224 each for the clef-flash production endpoint and CoSTA (Jeff); costs cover all 1,151 examples. The vertical axis spans 0.786--0.796.}
\label{fig:pareto}
\end{figure}

We separately generated router-selected answers and report examples with completed five-judge scores: 237 for the embedding router and 224 each for the endpoint and CoSTA (Jeff), out of 1,151.
Their mean overall scores are 0.787, 0.787, and 0.792, respectively.
Figure~\ref{fig:pareto} pairs these interim means with full-replay cost estimates.
Coverage is approximately one fifth, and the reported subsets differ in size; these results do not establish a quality advantage.

\section{Conclusion}

CoSTA uses one fine-tuned open-weight model to assign ordered model tiers from conversation state.
Context yields higher accuracy for fourteen of sixteen models, with gains of 1.9--4.2 percentage points for ten in single runs without significance tests.
Gemma 4 E4B reaches 88.0\%, compared with the best prompting accuracy of 72.0\%.
All checkpoints score lower on the raw previous-turn test, highlighting a potential training--serving input mismatch.
In offline replay, CoSTA (Jeff) outperforms the untuned production endpoint in accuracy and CARS with 12.2\% lower estimated downstream cost; this comparison combines fine-tuning and input changes.
\section*{Limitations}
\label{sec:limitations}

\paragraph{Scope.}
CoSTA is trained on one enterprise assistant and a fixed four-tier labeling scheme.
Results do not establish generalization across products, languages, or downstream model pools.
Synthetic evaluation changes topics, tier proportions, and annotation criteria, so it does not isolate domain transfer.
Changing tier definitions changes the prediction task; replacing downstream models requires reassessing their suitability for the assigned tiers.

\paragraph{Serving-time input.}
GPT-5.4 generated the summaries offline.
Deployment requires maintaining summaries during the conversation, adding computation excluded from our cost estimates.
Raw previous-turn evaluation changes both the input representation and test coverage.
The replay uses this input and therefore does not evaluate summary-based routing (Section~\ref{sec:replay}).

\paragraph{Prompt caching.}
Cost estimates omit cached-input discounts and may differ from billed costs.

\paragraph{Labels.}
Reference labels are five-model judgments, not human annotations or measurements of downstream model success.
Judges see raw history that latest-only omits and context compresses.
The tie-break favors less frequent tiers, potentially biasing evaluation between under- and over-routing.

\paragraph{Selection and variance.}
Each configuration uses one training seed.
Both model families select epochs by minimum validation loss and LoRA settings by maximum validation macro-F1.
Prompting configurations are selected on the test split, making their reported performance optimistic.
Appendix~\ref{app:results} reports all configurations.
Without repeated seeds or significance tests, the reliability of observed differences remains uncertain.

\paragraph{Comparison.}
The replay comparison with the production endpoint changes model backbone, fine-tuning, and input, so it cannot isolate context's contribution (Section~\ref{sec:replay}).
Interim answer-quality scores cover different-sized subsets of roughly one fifth of replay examples and do not establish a quality advantage.

\paragraph{Cost metric.}
CARS uses fixed penalty weights, one tier-price mapping, and an assumed 32,000-token output length.
Scores and cost comparisons may depend on these choices.
Costs exclude router and summarizer compute.
CARS penalizes tier errors but does not measure their effects on answer quality.

\paragraph{Reproducibility.}
Enterprise conversations are withheld.
The synthetic release cannot reproduce enterprise results because its examples and labeling conditions differ.
In the main comparison the synthetic benchmark is used only for evaluation; the five models fine-tuned on it are scored only on its held-out test split.

\section*{Ethical Considerations}

The proprietary enterprise conversations will not be released.
They were sent to five external model providers for labeling and to one for summarization.
Synthetic generation was also guided by real enterprise examples.
Only the synthetic corpus, with fictional entities, and the models fine-tuned on it are open-sourced.

The summarizer is instructed to omit names, email addresses, identifiers, file names, and URLs; summaries exclude raw tool values.
These instructions do not guarantee that summaries contain no personal data.
Likewise, fictional entities alone do not establish that synthetic examples contain no sensitive source information.

Under-routing can lower answer quality.
Training on one organization's traffic may produce uneven performance across users or languages.
Deployment monitoring should track under-routing and answer quality alongside cost.
\bibliography{draft_09}

\clearpage
\raggedbottom
\appendix

\section*{Appendices}
All the details needed for the experiments are given in the appendices below: inputs and prompts (Appendix~\ref{app:inputs}), data (Appendix~\ref{app:data}), training (Appendix~\ref{app:training}), additional results (Appendix~\ref{app:results}), and CARS (Appendix~\ref{app:cars}).

\section{Inputs and Prompts}
\label{app:inputs}

\subsection{Row fields}

Every row stores the same fields (Table~\ref{tab:fields}); the two training inputs differ only in which fields the router reads.
The label is stored separately as one of \texttt{simple}, \texttt{medium}, \texttt{complex}, or \texttt{reasoning}.

\begin{table}[H]
\centering
\scriptsize
\setlength{\tabcolsep}{3pt}
\begin{tabular}{@{}lccp{2.75cm}@{}}
\toprule
\textbf{Field} & \textbf{L} & \textbf{C} & \textbf{Description} \\
\midrule
\texttt{latest\_user\_prompt} & \checkmark & \checkmark & Current user message (turn $n$). \\
\texttt{rolling\_summary\_so\_far} & & \checkmark & One to two lines summarizing turns $1 \ldots n-1$; empty on single-turn rows. \\
\texttt{num\_turns\_so\_far} & & \checkmark & Index of the current turn. \\
\texttt{available\_tool\_summary} & & \checkmark & One line naming the tools the assistant could call. \\
\texttt{tools\_used\_recently} & & \checkmark & Names of tools called in turns $1 \ldots n-1$. \\
\texttt{recent\_tool\_result\_summary} & & \checkmark & One line describing the kind of result earlier tools returned, without raw values. \\
\bottomrule
\end{tabular}
\caption{Row fields and the inputs that read them (L = latest-only, C = context).}
\label{tab:fields}
\end{table}

An example context row from the open-source synthetic set (abridged):
\begin{scriptsize}
\begin{Verbatim}[breaklines=true]
{"latest_user_prompt": "Now cross-reference those
   shipping delays with the regional weather logs
   you pulled earlier and tell me which
   distribution hubs are most at risk next
   quarter.",
 "rolling_summary_so_far": "User is analyzing
   supply chain reliability for a fictional
   logistics firm, Northwind Freight Collective.
   In the prior turn, the assistant retrieved
   historical shipping delay records for three
   regional hubs and summarized average delay
   durations by month.",
 "num_turns_so_far": 2,
 "tools_used_recently": ["data_query",
   "weather_archive_lookup"],
 "recent_tool_result_summary": "Returned 14
   months of shipping delay records across three
   hubs and matching regional weather archive
   entries showing seasonal storm frequency."}
\end{Verbatim}
\end{scriptsize}
The latest-only input of the same row keeps only \texttt{latest\_user\_prompt}.

\subsection{Previous-turn (\nn) input}

The \nn{} input holds the current user message and the previous completed exchange, without tool fields.
The previous exchange contributes its user message and its completed assistant reply.
The current turn contributes user text only, a single-turn row contains only the current message, and a row whose previous turn is incomplete is dropped.
The system prompt for this input is given below. The user message is the instruction line, the JSON of the input, and the line \texttt{JSON output:}. The verbatim text of both follows; placeholders in angle brackets are replaced by the row values.

\paragraph{System prompt.}
\begin{scriptsize}
\begin{Verbatim}[breaklines=true]
You are a routing classifier for an assistant product.

Choose the difficulty bucket for the latest user prompt, using the conversation
context provided below.

CONTEXT DETAILS:

The input follows this structure:

{
  "turn_n": {
    "user_prompt": "<latest user prompt>"
  },
  "turn_n_minus_1": {
    "user_prompt": "<previous user prompt>",
    "assistant_response": "<completed assistant response>"
  },
  "turn_n_minus_2": {
    "user_prompt": "<earlier user prompt>",
    "assistant_response": "<completed assistant response>"
  }
}

Context usage:

- `turn_n` is the target prompt that must be classified.
- `turn_n` contains only the latest user prompt. It does not contain an
  assistant response.
- `turn_n_minus_1`, `turn_n_minus_2`, and earlier turns contain completed
  historical conversation context (user prompt + assistant response only).
- Historical assistant responses may be used to understand the latest prompt.
- Do not classify the historical turns separately.
- Do not use any response generated after `turn_n`.
- This variant does not include tool call history.

DIFFICULTY BUCKETS:

- simple: greeting, one-shot fact, definition, unit conversion, or short
  translation.
- medium: routine drafting, summarization, rewriting, explanation, or office
  task.
- complex: multi-part technical design, planning, comparison, or build work at
  depth, without proof, derivation, or causal inference.
- reasoning: proof, derivation, causal or statistical inference, step-by-step
  root-cause analysis, difficult debugging, or non-trivial coding.

OUTPUT FORMAT:

Reply with only one JSON object containing exactly this key:

{
  "difficulty": "simple"
}

The value of "difficulty" must be exactly one of:

- "simple"
- "medium"
- "complex"
- "reasoning"

Do not add extra keys. Do not include explanations, markdown, or any text outside
the JSON object.
\end{Verbatim}
\end{scriptsize}
\paragraph{User message.}
\begin{scriptsize}
\begin{Verbatim}[breaklines=true]
Classify the difficulty of turn_n using the conversation context below.

{
  "turn_n": {
    "user_prompt": "<latest user prompt>"
  },
  "turn_n_minus_1": {
    "user_prompt": "<previous user prompt>",
    "assistant_response": "<completed previous response>"
  }
}

JSON output:
\end{Verbatim}
\end{scriptsize}

\subsection{Summarizer}

For a target turn $n$, GPT-5.4 receives every earlier user and assistant turn and every tool call of those turns (name, input, and output), including intervening turns that were not selected as targets, and nothing from turn $n$ or later.
It writes \texttt{rolling\_summary\_so\_far} (one to two lines, earlier turns only) and \texttt{recent\_tool\_result\_summary} (one line describing the kind of result returned, with no raw values), in two separate calls, each with its own system prompt.
It does not assign a tier, and these calls are separate from its labeling call.
Tool names and the turn count are copied from the trace.
The raw context of a call is capped at 100,000 characters; a longer context keeps its most recent part, preceded by a line stating that earlier context was omitted.
Each call may return up to 1,024 tokens, and the returned text is clipped to 500 characters for the rolling summary and 300 for the tool summary.
A field is generated only when the row has earlier turns or earlier tool activity; otherwise it is left empty.
The placeholders in braces are replaced by the earlier turns, the tool names, and the bounded tool input and output.

\paragraph{Rolling summary, system prompt.}
\begin{scriptsize}
\begin{Verbatim}[breaklines=true]
You write compact routing-state summaries
for an AI assistant product. You never answer the user; you only compress
prior conversation state for a downstream routing classifier.

Rules:
- 1-2 short lines, at most 500 characters total.
- Describe the user's task, important constraints, and prior task state.
- Do not include names, emails, ids, filenames, urls, or raw data values.
- Do not describe or reference the latest user turn -- summarize only what
  came BEFORE it.
- Return only the summary text. No JSON, no markdown, no preamble.
\end{Verbatim}
\end{scriptsize}
\paragraph{Rolling summary, user message.}
\begin{scriptsize}
\begin{Verbatim}[breaklines=true]
Prior conversation (before the latest user turn):
{prior_turns_text}

Write the routing-state summary now.
\end{Verbatim}
\end{scriptsize}
\paragraph{Tool summary, system prompt.}
\begin{scriptsize}
\begin{Verbatim}[breaklines=true]
You write compact tool-activity
summaries for an AI assistant product's routing classifier. You never answer
the user; you only summarize what recent tool calls found or produced.

Rules:
- One short line, at most 300 characters.
- Describe only the KIND of information found or produced (for example "a
  schema file and matching data rows were inspected"), never raw values.
- Do not include file paths, ids, names, urls, or raw data snippets.
- Return only the summary text. No JSON, no markdown, no preamble.
\end{Verbatim}
\end{scriptsize}
\paragraph{Tool summary, user message.}
\begin{scriptsize}
\begin{Verbatim}[breaklines=true]
Tool names used: {tool_names}
Bounded tool input/output:
{tool_io_text}

Write the tool-activity summary now.
\end{Verbatim}
\end{scriptsize}

\subsection{Labeling prompt}

Each of the five judges receives the conversation and the same system prompt:
\begin{scriptsize}
\begin{Verbatim}[breaklines=true]
You are one of five independent judges labeling
a routing dataset for an assistant product.
Every judge sees the identical conversation
context. Classify the LATEST user prompt by
interpreting it in light of any supplied
context. Use context only when it is non-empty
and relevant; when no context is supplied,
classify the latest prompt alone. Do not
classify prior turns themselves.

Buckets:
- simple: greeting, one-shot fact, definition,
  unit conversion, or short translation.
- medium: routine drafting, summarization,
  rewrite, explanation, or office task.
- complex: multi-part technical design,
  planning, comparison, or build work at depth,
  without proof, derivation, or causal
  inference.
- reasoning: proof, derivation, causal or
  statistical inference, stepwise root cause,
  difficult debugging, or non-trivial coding.

There is no reasoning_coding bucket. Coding and
hard-reasoning work is reasoning.

Reply with only one JSON object, exactly these
keys, no markdown:
{"bucket": "simple | medium | complex |
            reasoning",
 "reason": "<one short sentence why that
            bucket>"}

Do not output a confidence value. Do not output
a summary. Do not copy the user prompt verbatim
into reason. Do not add extra keys.
\end{Verbatim}
\end{scriptsize}
The \texttt{reason} field is never shown to a router; it is stored with the label and appears only in the decoder training target (Appendix~\ref{app:training}).

\subsection{Prompting of untuned models}

Untuned decoders are scored with 0, 1, 3, and 5 in-context examples on both inputs.
For each shot count there are ten example packs, each a fixed set of labeled rows placed before the test row, and the test set is scored once per pack.
Table~\ref{tab:prompt} reports the best pack of the best condition of each model.
Decoding is greedy with at most 256 new tokens.
The decision models receive the same row fields as a state, together with a question and criteria (below), and score the four tiers directly (Table~\ref{tab:readouts}); they have only a zero-shot condition.
The example packs are built only from the training split, and each pack is matched to the prompt mode of the row it accompanies.
Qwen3 thinking mode is disabled for these runs (\texttt{enable\_thinking=False}).
SmolLM2 is scored with a sequence length of 8,192 tokens and a latest-message limit of 1,000 characters; the character limit keeps the opening of the message, and sequences are truncated on the left so that the latest request is kept.
The other decoders use a sequence length of 28,000 tokens and a latest-message limit of 12,000 characters.
\paragraph{Router prompts.}
Each router call sends one system message and one user message. The context system prompt is used with the context input, and the latest-only system prompt with the latest-only input. Fine-tuned decoders are queried with the same system and user messages and no few-shot examples. Qwen3 thinking is disabled, and the tokenizer's chat template is applied with the generation prompt.
For fine-tuning, each training row is rendered as the same system and user messages followed by an assistant message holding the target in compact JSON; the chat template is applied without the generation prompt and with thinking disabled, and only the assistant message enters the loss:
\par\vspace{0.8\baselineskip}
\begin{scriptsize}
\begin{Verbatim}[breaklines=true]
{"difficulty":"<tier>","reason":"<reason>"}
\end{Verbatim}
\end{scriptsize}

\paragraph{System prompt, context input.}
\begin{scriptsize}
\begin{Verbatim}[breaklines=true]
You are a routing classifier for an assistant product.

Choose the difficulty bucket for the latest user prompt, using the conversation
context (what happened so far, tools, turn count).

Buckets:
- simple: greeting, one-shot fact, definition, unit conversion, or short translation.
- medium: routine drafting, summarization, rewrite, explanation, or office task.
- complex: multi-part technical design, planning, comparison, or build work at
  depth, without proof, derivation, or causal inference.
- reasoning: proof, derivation, causal or statistical inference, stepwise root
  cause, difficult debugging, or non-trivial coding.

There is no reasoning_coding bucket. Coding and hard-reasoning work is reasoning.

Reply with only one JSON object, exactly these keys, no markdown:
{
  "difficulty": "simple | medium | complex | reasoning",
  "reason": "<one short sentence why that bucket>"
}

Do not copy the user prompt verbatim into reason.
Do not add extra keys.
\end{Verbatim}
\end{scriptsize}
\paragraph{System prompt, latest-only input.}
\begin{scriptsize}
\begin{Verbatim}[breaklines=true]
You are a routing classifier for an assistant product.

Choose the difficulty bucket using only the latest user prompt.

Buckets:
- simple: greeting, one-shot fact, definition, unit conversion, or short translation.
- medium: routine drafting, summarization, rewrite, explanation, or office task.
- complex: multi-part technical design, planning, comparison, or build work at
  depth, without proof, derivation, or causal inference.
- reasoning: proof, derivation, causal or statistical inference, stepwise root
  cause, difficult debugging, or non-trivial coding.

There is no reasoning_coding bucket. Coding and hard-reasoning work is reasoning.

Reply with only one JSON object, exactly these keys, no markdown:
{
  "difficulty": "simple | medium | complex | reasoning",
  "reason": "<one short sentence why that bucket>"
}

Do not copy the user prompt verbatim into reason.
Do not add extra keys.
\end{Verbatim}
\end{scriptsize}
\paragraph{User message, context input.}
\begin{scriptsize}
\begin{Verbatim}[breaklines=true]
Latest user prompt: <latest user prompt>
Turns so far: 2
What happened so far: <summary of earlier turns>
Available tools: <tools the assistant could call>
Tools used recently: <tool name>
Latest tool result: <kind of tool result>
JSON output:
\end{Verbatim}
\end{scriptsize}
\paragraph{User message, latest-only input.}
\begin{scriptsize}
\begin{Verbatim}[breaklines=true]
Latest user prompt: <latest user prompt>
JSON output:
\end{Verbatim}
\end{scriptsize}
\paragraph{Few-shot examples.}
Each example is rendered as a user message of the same form, followed by an assistant message holding its label in compact JSON. The target message follows the examples.
\par\vspace{0.8\baselineskip}
\begin{scriptsize}
\begin{Verbatim}[breaklines=true]
user:
Latest user prompt: <latest user prompt>
Turns so far: 2
What happened so far: <summary of earlier turns>
Available tools: <tools the assistant could call>
Tools used recently: <tool name>
Latest tool result: <kind of tool result>
JSON output:

assistant:
{"difficulty":"simple","reason":"<one short sentence>"}
\end{Verbatim}
\end{scriptsize}
\paragraph{Decision-model input.}
A decision model does not receive the decoder's system and user messages. Each call has three parts, and the same three parts are used in training, in zero-shot prompting on the test split, and on the synthetic set. The criteria do not change between those three uses. On the synthetic set the decoders instead receive the synthetic tier definitions (Appendix~\ref{app:synthetic}); the decision models do not.
\begin{itemize}
  \setlength{\itemsep}{0pt}
  \item \textbf{State.} For the context input, the state holds \texttt{latest\_user\_prompt}, \texttt{rolling\_summary\_so\_far}, \texttt{num\_turns\_so\_far}, \texttt{available\_tool\_summary}, \texttt{tools\_used\_recently}, \texttt{recent\_tool\_result\_summary}, and \texttt{has\_attachments}. For the latest-only input, the state holds only \texttt{latest\_user\_prompt}.
  \item \textbf{Question.} Context: ``Select the LLM routing difficulty for this user turn given the latest prompt, conversation summary, and tool context.'' Latest-only: ``Select the LLM routing difficulty for this user turn using only the latest user prompt.''
  \item \textbf{Criteria.} simple: straightforward lookup, rewrite, formatting, or a single-step instruction with little ambiguity. medium: a multi-step but routine task, such as drafting, light analysis, translation, or a structured transformation without deep reasoning. complex: nontrivial planning, multi-constraint design, debugging across components, or domain-heavy synthesis that is not primarily a proof. reasoning: careful deduction, causal analysis, mathematics or logic, troubleshooting diagnosis, or multi-hop justification.
\end{itemize}

\paragraph{Parsing a tier from decoder output.}
Any reasoning block is removed and a code fence is unwrapped. If the output contains a JSON object whose \texttt{difficulty} field is one of the four labels, that label is used. Otherwise the first line, then the first word, and finally the first tier name anywhere in the text are checked in that order. An output with no tier name is recorded as \texttt{unknown} and counted as a hallucination (Section~\ref{sec:models}).

\begin{table}[tb]
\centering
\scriptsize
\setlength{\tabcolsep}{3pt}
\begin{tabular}{@{}lp{2.2cm}p{2.6cm}@{}}
\toprule
\textbf{Model} & \textbf{Backbone} & \textbf{Readout; maximum input} \\
\midrule
Laya-multilingual & mmBERT-base & Classification head; 8,192 tokens \\
TinyJev-0.6B & Qwen3-0.6B-Base & Pointer head (dim.\ 256); 12,288 state tokens, 2,048 per option \\
Jeff & Qwen3-4B-Instruct-2507 & First-token logits of each label; 34,816 tokens in total \\
Nemotron Decision 8B & Ministral 3 8B, bidirectional & Option scores at a readout token; 131,072 tokens (model limit) \\
clef-flash & Qwen3.5-9B & Option logits of the joint schema head; 16,384 tokens \\
\bottomrule
\end{tabular}
\caption{Decision-model readouts.}
\label{tab:readouts}
\end{table}

\section{Data}
\label{app:data}

\subsection{Collection rules}

\begin{itemize}
  \setlength{\itemsep}{0pt}
  \item \textbf{Source.} Conversations of an internal enterprise assistant that serves models from several providers, recorded as Langfuse sessions and traces.
  \item \textbf{Categories.} A session is tool-using only when a tool was actually called, including valid calls with an empty argument object; a tool that was only offered does not count.
  \item \textbf{Attachments.} A session with a file attachment anywhere is removed, in every category, because the attachment makes the input too large to fine-tune on these models.
  \item \textbf{Volume.} Collection targeted up to 1,500 sessions per category while keeping the natural traffic distribution, without a date filter.
  \item \textbf{Target turns.} In a multi-turn session, turn 1 is skipped, and at most three target turns are kept, at least two turn indices apart (an early, a middle, and the latest turn). A session of three turns gives turn 2; of five turns, turns 2 and 5; of eight turns, turns 2, 5, and 8.
  \item \textbf{Context.} The cap limits how many rows a session contributes, not how much history a row sees.
  \item \textbf{Splits.} All rows of a session stay in the same split.
\end{itemize}

\subsection{Labels and tie-break}

Of the 213 rows without a three-vote majority, 100 are single-turn, 24 multi-turn without tools, and 89 multi-turn with tools.
The tie-break favors the less frequent tiers: reasoning (704), complex (1,065), and simple (1,830) each have fewer majority labels than medium (4,244), and the rule ranks them in that order (Table~\ref{tab:tiebreak}).
It assigns each row to the first rule that matches: at least two reasoning votes give reasoning; otherwise at least two complex votes give complex; otherwise at least two simple votes give simple; otherwise the row is dropped.
Per tier, the rule adds 98 reasoning, 59 complex, and 47 simple examples, and none to medium.
All nine dropped rows have the pattern two medium, one simple, one complex, and one reasoning.
The majority labels of the other 7,843 rows are unchanged.

\begin{table}[tb]
\centering
\small
\begin{tabular}{lrrrr}
\toprule
\textbf{Tier} & \textbf{Majority} & \textbf{Added} & \textbf{Final} & \textbf{Share} \\
\midrule
simple & 1,830 & +47 & 1,877 & 23.3\% \\
medium & 4,244 & +0 & 4,244 & 52.7\% \\
complex & 1,065 & +59 & 1,124 & 14.0\% \\
reasoning & 704 & +98 & 802 & 10.0\% \\
\midrule
Total & 7,843 & +204 & 8,047 & \\
\bottomrule
\end{tabular}
\caption{Effect of the tie-break.}
\label{tab:tiebreak}
\end{table}

\subsection{Composition}

Table~\ref{tab:category} gives the number of rows per category and tier.

\begin{table}[tb]
\centering
\scriptsize
\setlength{\tabcolsep}{3pt}
\begin{tabular}{lrrrrr}
\toprule
\textbf{Category} & \textbf{Simple} & \textbf{Medium} & \textbf{Complex} & \textbf{Reason.} & \textbf{Total} \\
\midrule
\multicolumn{6}{l}{\emph{All 8,047 rows}} \\
Single-turn & 979 & 1,925 & 751 & 408 & 4,063 \\
Multi, no tools & 324 & 849 & 39 & 117 & 1,329 \\
Multi, tools & 574 & 1,470 & 334 & 277 & 2,655 \\
\midrule
\multicolumn{6}{l}{\emph{Test split}} \\
Single-turn & 147 & 290 & 113 & 61 & 611 \\
Multi, no tools & 48 & 127 & 6 & 17 & 198 \\
Multi, tools & 86 & 221 & 50 & 41 & 398 \\
\midrule
\multicolumn{6}{l}{\emph{Rows dropped from the \nn{} test}} \\
All & 14 & 31 & 5 & 6 & 56 \\
\bottomrule
\end{tabular}
\caption{Rows by session type (single-turn chat; multi-turn chat without tools; multi-turn chat with tools) and tier. Multi-turn rows are more often medium (58.2\%) than single-turn rows (47.4\%), and less often complex (9.4\% against 18.5\%). Tier and category shares are within 0.3 points of the full set in every split.}
\label{tab:category}
\end{table}

\subsection{Synthetic dataset card}
\label{app:synthetic}

The 6,000 synthetic rows are new conversations written with Claude, with fictional entities and no file attachments.
Each row has the fields of Table~\ref{tab:fields} and a label \texttt{output.difficulty}, together with a \texttt{source.turn\_bucket} field giving the session structure.
Every structure is balanced across the four tiers: 750 single-turn rows and 375 rows of each multi-turn structure per tier.
In multi-turn rows the latest message is much shorter than in single-turn rows, and the rest of the request is carried by the summary (Table~\ref{tab:synthstats}).
The 1,500 rows per tier are a cap, so the open-source set stays small and balanced and can be used for fine-tuning.
Apart from the five models of Section~\ref{sec:synth-ft}, no reported checkpoint was trained on this set, and the synthetic transfer scores (Section~\ref{sec:synth-results}) are from 16-bit checkpoints.

\paragraph{Labels.}
The synthetic labels come from the same five models as the enterprise labels (GPT-5.4, Claude Opus 4.8, Gemini 3.6 Flash, Kimi K3, and GLM 5.2), and the final tier is their majority.
Unlike the enterprise labeling, each model receives the seven row fields as one JSON user message, not the raw history, and returns only \texttt{\{"difficulty": "<tier>"\}}, with no reason.
The tier definitions are written for this set:
\begin{itemize}
  \setlength{\itemsep}{0pt}
  \item \textbf{simple}: a short, direct request with little interpretation or execution planning;
  \item \textbf{medium}: a request needing some context, transformation, or multiple straightforward steps;
  \item \textbf{complex}: a multi-constraint, multi-step, domain-specific, or tool-dependent task;
  \item \textbf{reasoning}: a task dominated by deep analysis, competing constraints, non-trivial deduction, or sustained planning.
\end{itemize}

\paragraph{Evaluation prompt.}
The decoders are scored zero-shot with the context user message of Appendix~\ref{app:inputs} and the system prompt below, which replaces the enterprise tier definitions with the synthetic ones. The decision models keep the state, question, and criteria of Appendix~\ref{app:inputs}; only the state values come from the synthetic row.
Decoding is greedy, with at most 64 new tokens, a sequence length of 28,000 tokens, and Qwen3 thinking disabled.
\par\vspace{0.8\baselineskip}
\begin{scriptsize}
\begin{Verbatim}[breaklines=true]
You are a routing classifier for an assistant product.

Choose the difficulty bucket for the latest user prompt, using the conversation
context (what happened so far, tools, turn count).

Buckets:
- simple: a short, direct request with little interpretation or execution planning.
- medium: a request needing some context, transformation, or multiple straightforward steps.
- complex: a multi-constraint, multi-step, domain-specific, or tool-dependent task.
- reasoning: a task dominated by deep analysis, competing constraints, nontrivial deduction, or sustained planning.

There is no reasoning_coding bucket. Coding and hard-reasoning work is reasoning.

Reply with only one JSON object, exactly these keys, no markdown:
{
  "difficulty": "simple | medium | complex | reasoning",
  "reason": "<one short sentence why that bucket>"
}

Do not copy the user prompt verbatim into reason.
Do not add extra keys.
\end{Verbatim}
\end{scriptsize}

\begin{table}[tb]
\centering
\scriptsize
\setlength{\tabcolsep}{3pt}
\begin{tabular}{@{}lrrrrr@{}}
\toprule
\textbf{Structure} & \textbf{Latest} & \textbf{Summ.} & \textbf{Turns} & \textbf{Used} & \textbf{Avail.} \\
\midrule
Single-turn & 53 & -- & 1 (1) & 0 & 562 \\
Multi, no tools & 21 & 33 & 2 (16) & 28 & 1,048 \\
Multi, tools & 19 & 25 & 2 (23) & 1,499 & 1,500 \\
\bottomrule
\end{tabular}
\caption{Synthetic set: median words of the latest message (Latest) and of the rolling summary (Summ.), median (maximum) turn count, rows naming a used tool (Used), and rows with an available-tool summary (Avail.).}
\label{tab:synthstats}
\end{table}

\section{Training Details}
\label{app:training}

\paragraph{Shared settings.}
Every model is trained with a LoRA adapter on the splits of Table~\ref{tab:composition}, for the four $(r, \alpha)$ settings and the two inputs.
Each configuration is trained once.
Validation runs after every epoch, and training stops after two epochs without improvement in validation loss.
For both decoders and decision models, the saved adapter is the checkpoint with the lowest validation loss, which need not be the final epoch.
The reported setting is the one with the highest macro-F1 of the four.

\paragraph{Decoders.}
Decoders are trained with the class-weighted token cross-entropy below, with Transformers, PEFT, and Unsloth.
Table~\ref{tab:decodersettings} gives the settings shared by the eleven decoders.
The optimizer is AdamW with a linear learning-rate schedule: the rate rises over the first 5\% of training steps and then decays linearly; these are the Transformers defaults, as neither is set explicitly.
A checkpoint is saved after every epoch, at most two are kept, and the one with the lowest validation loss is restored at the end of training.
At inference the decoding is greedy; for test scoring the base model is loaded in 16-bit with Unsloth and the adapter is applied with PEFT.
The training sequence length is 4,096 tokens; scoring uses 28,000 tokens, except SmolLM2, which uses 8,192 (Appendix~\ref{app:inputs}).
Qwen3 thinking mode is disabled.

\begin{table}[tb]
\centering
\footnotesize
\begin{tabular}{ll}
\toprule
\textbf{Parameter} & \textbf{Value} \\
\midrule
Optimizer & AdamW \\
Learning rate & $1 \times 10^{-4}$, linear decay \\
Epochs (maximum) & 8 \\
Batch $\times$ accumulation & 2 $\times$ 8 (effective 16) \\
Training sequence length & 4,096 tokens \\
Warmup ratio & 0.05 \\
Weight decay & 0 \\
Seed & 17 \\
LoRA arithmetic & BF16 \\
LoRA ranks; alphas & 8, 16; 16, 32 \\
Target modules & q, k, v, o, gate, up, down \\
Early stopping & patience 2, validation loss \\
\bottomrule
\end{tabular}
\caption{Decoder fine-tuning settings. The same values are used for every decoder and both inputs.}
\label{tab:decodersettings}
\end{table}

\paragraph{Decision models.}
Table~\ref{tab:decisionsettings} gives the settings of Laya-multilingual, TinyJev-0.6B, Jeff, and clef-flash.
Nemotron Decision 8B is trained with the same four $(r, \alpha)$ settings and a learning rate of $10^{-4}$.
Each decision model is trained with a soft cross-entropy between its four tier scores and the distribution of the five judge votes, weighted per row by the class weight of the row's tier.
The four models in Table~\ref{tab:decisionsettings} are optimized with AdamW and a cosine learning-rate schedule, and training stops after 20 epochs at the latest.
Training uses PEFT on PyTorch.
At 16-bit, evaluation runs a single forward pass in Hugging Face Transformers, in FP16 for Laya-multilingual and TinyJev-0.6B and in BF16 for Jeff and clef-flash.
\begin{table}[tb]
\centering
\scriptsize
\setlength{\tabcolsep}{2pt}
\begin{tabular}{@{}lcccc@{}}
\toprule
 & \textbf{Laya} & \textbf{TinyJev} & \textbf{Jeff} & \textbf{clef-flash} \\
\midrule
LoRA dropout & 0.05 & 0.05 & 0.05 & 0.05 \\
LR (backbone) & $2.5{\times}10^{-5}$ & $2{\times}10^{-5}$ & $10^{-4}$ & $10^{-4}$ \\
LR (head) & $10^{-4}$ & $10^{-4}$ & -- & -- \\
Batch $\times$ accum. & 4 $\times$ 8 & 2 $\times$ 8 & 1 $\times$ 16 & 1 $\times$ 16 \\
Weight decay & 0.01 & 0.01 & 0.01 & 0.01 \\
Grad.\ clipping & 1.0 & 1.0 & 1.0 & 1.0 \\
Max.\ epochs & 20 & 20 & 20 & 20 \\
\bottomrule
\end{tabular}
\caption{Decision-model settings. LoRA targets are the attention and dense projections (Laya-multilingual), the backbone and pointer head (TinyJev-0.6B), the q, k, v, o projections (Jeff), and the q, k, v, o projections plus the joint head (clef-flash). Laya-multilingual, TinyJev-0.6B, and clef-flash start from released checkpoints; Jeff is a new adapter.}
\label{tab:decisionsettings}
\end{table}

\paragraph{Class weights and loss.}
The class weight of tier $c$ is $w_c = n / (K\, n_c)$, computed on the training split ($n = 5{,}633$, $K = 4$): 1.0717 for simple (1,314 rows), 0.4742 for medium (2,970), 1.7894 for complex (787), and 2.5058 for reasoning (562).
For decoders, every assistant target token of a row carries that row's weight, and the batch loss is
\begin{equation}
L = \frac{\sum_{i,t} w_{c_i}\, m_{i,t}\, \mathrm{CE}_{i,t}}{\sum_{i,t} w_{c_i}\, m_{i,t}},
\end{equation}
where $m_{i,t}$ is 1 on assistant target tokens and 0 on prompt and padding tokens.
The same weighted loss is used for validation.

\paragraph{Selection.}
Each run is scored once on the test split.
The setting reported in Table~\ref{tab:finetune} is the one with the highest macro-F1 of the four. For decoders this is measured on the validation split, so the reported setting is not always the best cell on the test split.
Tables~\ref{tab:grid}, \ref{tab:loractx}, and~\ref{tab:loralat} give all four settings.
The 4-bit, \nn{}, and synthetic evaluations use that reported context checkpoint. The synthetic scores are from the 16-bit checkpoints.

\section{Additional Results}
\label{app:results}

\paragraph{Prompting cells.}
The best prompting cells of Table~\ref{tab:prompt} are: Gemma 3 270M, latest-only 3-shot; LFM2.5 350M, context 1-shot; SmolLM2 360M, context 3-shot; Qwen3-0.6B, context 5-shot; Qwen3.5-0.8B, context 5-shot; Qwen2.5-1.5B, context 3-shot; Qwen3-1.7B, latest-only 3-shot; Qwen2.5-3B, context 3-shot; Qwen3-4B, latest-only 1-shot; Gemma 4 E4B, context 3-shot; Qwen3.5-9B, context 3-shot; and all five decision models, context zero-shot.
Table~\ref{tab:zeroshot} gives the untuned decision models on both inputs.

\begin{table}[tb]
\centering
\scriptsize
\setlength{\tabcolsep}{2.5pt}
\begin{tabular}{llccccc}
\toprule
\textbf{Model} & \textbf{Input} & \textbf{Acc / F1} & \textbf{S} & \textbf{M} & \textbf{C} & \textbf{R} \\
\midrule
Embedding & latest & 27.3 / 0.278 & .324 & .245 & .268 & .275 \\
Laya & context & 26.2 / 0.174 & .399 & .099 & .167 & .031 \\
Laya & latest & 24.4 / 0.126 & .390 & .077 & .025 & .014 \\
TinyJev & context & 29.7 / 0.285 & .198 & .354 & .283 & .306 \\
TinyJev & latest & 23.7 / 0.223 & .075 & .241 & .269 & .308 \\
Jeff & context & 60.7 / 0.471 & .594 & .676 & .582 & .033 \\
Jeff & latest & 50.0 / 0.404 & .536 & .511 & .537 & .033 \\
Nemotron & context & 51.4 / 0.532 & .527 & .477 & .605 & .519 \\
Nemotron & latest & 47.8 / 0.500 & .502 & .420 & .567 & .512 \\
clef-flash & context & 60.1 / 0.558 & .612 & .624 & .631 & .367 \\
clef-flash & latest & 57.2 / 0.545 & .586 & .577 & .600 & .417 \\
\bottomrule
\end{tabular}
\caption{Untuned decision models and the embedding router, zero-shot, with per-tier F1 (simple, medium, complex, reasoning).}
\label{tab:zeroshot}
\end{table}

\paragraph{Decision-model LoRA grid.}
Table~\ref{tab:grid} gives all four LoRA settings of the decision models at 16-bit; the hallucination rate is 0\% in every run. The reported setting is the one with the highest macro-F1 of the four.
For Jeff, Nemotron Decision 8B, and clef-flash, every context run scores above every latest-only run, whereas for Laya-multilingual the best latest-only run is 2.3 points above the best context run.

\paragraph{Decoder prompting grid.}
Tables~\ref{tab:shotctx} and~\ref{tab:shotlat} give every decoder before fine-tuning, at zero, one, three, and five shots, on the 1,207-row test. Zero-shot is a single run. Each other cell is the best of ten example packs, chosen on the test split, and is therefore optimistic. Bold marks, for each decoder, the shot count with the highest macro-F1 on that input; Table~\ref{tab:prompt} reports the best across both inputs.

\paragraph{Decoder LoRA grid.}
Tables~\ref{tab:loractx} and~\ref{tab:loralat} give all four LoRA settings of the decoders at 16-bit on the 1,207-row test. Bold marks the setting reported in Table~\ref{tab:finetune}, which is selected on validation macro-F1 and is therefore not always the best cell on the test split.

\begin{table}[tb]
\centering
\scriptsize
\setlength{\tabcolsep}{2pt}
\resizebox{\columnwidth}{!}{%
\begin{tabular}{llcccc}
\toprule
\textbf{Model} & \textbf{Input} & \textbf{r8 $\alpha$16} & \textbf{r8 $\alpha$32} & \textbf{r16 $\alpha$16} & \textbf{r16 $\alpha$32} \\
\midrule
Laya-multilingual & context & 63.4 / 0.543 & 66.6 / 0.589 & 67.2 / 0.602 & \textbf{67.9 / 0.620} \\
Laya-multilingual & latest-only & 68.8 / 0.618 & \textbf{70.2 / 0.628} & 68.1 / 0.594 & 69.3 / 0.617 \\
TinyJev-0.6B & context & 77.6 / 0.742 & 79.8 / 0.769 & 78.5 / 0.751 & \textbf{82.1 / 0.794} \\
TinyJev-0.6B & latest-only & 75.6 / 0.719 & 77.1 / 0.732 & 74.8 / 0.711 & \textbf{78.9 / 0.763} \\
Jeff & context & 83.9 / 0.812 & 82.6 / 0.802 & 82.6 / 0.801 & \textbf{85.4 / 0.831} \\
Jeff & latest-only & 80.6 / 0.778 & \textbf{81.7 / 0.790} & 78.5 / 0.743 & 81.0 / 0.786 \\
Nemotron Decision 8B & context & \textbf{85.7 / 0.843} & 84.3 / 0.830 & 85.4 / 0.839 & 83.7 / 0.823 \\
Nemotron Decision 8B & latest-only & \textbf{81.9 / 0.795} & 80.7 / 0.781 & 81.8 / 0.793 & 78.7 / 0.763 \\
clef-flash & context & \textbf{87.9 / 0.862} & 86.5 / 0.843 & 86.4 / 0.839 & 86.0 / 0.838 \\
clef-flash & latest-only & 84.6 / 0.825 & 83.8 / 0.816 & \textbf{85.2 / 0.826} & 83.8 / 0.819 \\
\bottomrule
\end{tabular}}
\caption{Decision-model LoRA grid at 16-bit on the 1,207-row test, accuracy (\%) / macro-F1. Bold marks the reported setting, the one with the highest macro-F1.}
\label{tab:grid}
\end{table}

\begin{table}[tb]
\centering
\scriptsize
\setlength{\tabcolsep}{3pt}
\begin{tabular}{lcccc}
\toprule
\textbf{Model} & \textbf{0-shot} & \textbf{1-shot} & \textbf{3-shot} & \textbf{5-shot} \\
\midrule
Gemma 3 270M & 24.1 / 0.097 & 12.8 / 0.117 & \textbf{13.4 / 0.143} & 12.9 / 0.135 \\
LFM2.5 350M & 31.2 / 0.212 & \textbf{50.6 / 0.335} & 14.9 / 0.131 & 12.0 / 0.119 \\
SmolLM2 360M & 51.8 / 0.205 & 51.8 / 0.243 & \textbf{37.5 / 0.266} & 13.0 / 0.120 \\
Qwen3-0.6B & 52.9 / 0.355 & 45.4 / 0.382 & 48.4 / 0.349 & \textbf{54.1 / 0.400} \\
Qwen3.5-0.8B & 55.0 / 0.272 & 59.4 / 0.473 & 47.8 / 0.439 & \textbf{53.6 / 0.475} \\
Qwen2.5-1.5B & 44.8 / 0.260 & 40.3 / 0.378 & \textbf{39.0 / 0.387} & 32.8 / 0.326 \\
Qwen3-1.7B & 56.0 / 0.418 & \textbf{52.7 / 0.496} & 51.9 / 0.490 & 50.1 / 0.483 \\
Qwen2.5-3B & 44.9 / 0.341 & 52.3 / 0.481 & \textbf{59.4 / 0.516} & 45.2 / 0.450 \\
Qwen3-4B & 58.8 / 0.475 & 61.0 / 0.579 & \textbf{60.6 / 0.587} & 58.9 / 0.553 \\
Gemma 4 E4B & 67.9 / 0.506 & 70.0 / 0.668 & \textbf{72.0 / 0.671} & 69.8 / 0.610 \\
Qwen3.5-9B & 63.3 / 0.596 & 70.7 / 0.675 & \textbf{71.9 / 0.696} & 69.5 / 0.675 \\
\bottomrule
\end{tabular}
\caption{Untuned decoders on the context input, accuracy (\%) / macro-F1. Bold marks, for each decoder, the shot count with the highest macro-F1 on this input. Table~\ref{tab:prompt} reports the best across both inputs.}
\label{tab:shotctx}
\end{table}

\begin{table}[tb]
\centering
\scriptsize
\setlength{\tabcolsep}{3pt}
\begin{tabular}{lcccc}
\toprule
\textbf{Model} & \textbf{0-shot} & \textbf{1-shot} & \textbf{3-shot} & \textbf{5-shot} \\
\midrule
Gemma 3 270M & 23.8 / 0.099 & 13.6 / 0.124 & \textbf{17.5 / 0.175} & 16.4 / 0.167 \\
LFM2.5 350M & 28.3 / 0.197 & \textbf{47.4 / 0.318} & 39.9 / 0.276 & 12.1 / 0.116 \\
SmolLM2 360M & 47.4 / 0.198 & \textbf{50.0 / 0.229} & 20.8 / 0.226 & 14.0 / 0.112 \\
Qwen3-0.6B & 54.0 / 0.384 & 38.5 / 0.317 & 43.6 / 0.375 & \textbf{49.2 / 0.386} \\
Qwen3.5-0.8B & 51.6 / 0.291 & 46.6 / 0.386 & 37.2 / 0.366 & \textbf{50.9 / 0.461} \\
Qwen2.5-1.5B & 48.1 / 0.293 & \textbf{36.1 / 0.382} & 35.9 / 0.359 & 31.8 / 0.345 \\
Qwen3-1.7B & 46.5 / 0.387 & 46.6 / 0.446 & \textbf{52.5 / 0.500} & 50.2 / 0.498 \\
Qwen2.5-3B & 33.8 / 0.253 & \textbf{48.1 / 0.459} & 42.7 / 0.408 & 40.8 / 0.396 \\
Qwen3-4B & 58.2 / 0.475 & \textbf{61.3 / 0.591} & 60.8 / 0.587 & 55.8 / 0.540 \\
Gemma 4 E4B & 68.8 / 0.525 & 68.0 / 0.626 & \textbf{68.2 / 0.661} & 66.9 / 0.616 \\
Qwen3.5-9B & 67.8 / 0.633 & \textbf{71.7 / 0.681} & 68.7 / 0.647 & 64.3 / 0.633 \\
\bottomrule
\end{tabular}
\caption{Untuned decoders on the latest-only input, accuracy (\%) / macro-F1. Bold marks, for each decoder, the shot count with the highest macro-F1 on this input. Table~\ref{tab:prompt} reports the best across both inputs.}
\label{tab:shotlat}
\end{table}

\begin{table}[tb]
\centering
\scriptsize
\setlength{\tabcolsep}{3pt}
\begin{tabular}{lcccc}
\toprule
\textbf{Model} & \textbf{r8 $\alpha$16} & \textbf{r8 $\alpha$32} & \textbf{r16 $\alpha$16} & \textbf{r16 $\alpha$32} \\
\midrule
Gemma 3 270M & 75.3 / 0.686 & 70.6 / 0.659 & \textbf{76.0 / 0.707} & 72.6 / 0.670 \\
LFM2.5 350M & \textbf{74.7 / 0.726} & 71.2 / 0.695 & 75.1 / 0.729 & 73.9 / 0.719 \\
SmolLM2 360M & 75.1 / 0.715 & \textbf{74.5 / 0.712} & 75.0 / 0.710 & 74.0 / 0.706 \\
Qwen3-0.6B & 77.6 / 0.736 & 79.9 / 0.758 & \textbf{76.8 / 0.727} & 78.0 / 0.739 \\
Qwen3.5-0.8B & 80.2 / 0.769 & 77.6 / 0.732 & \textbf{80.3 / 0.763} & 78.2 / 0.741 \\
Qwen2.5-1.5B & 76.2 / 0.709 & 75.6 / 0.657 & \textbf{76.8 / 0.719} & 75.9 / 0.659 \\
Qwen3-1.7B & \textbf{81.5 / 0.790} & 79.2 / 0.768 & 81.7 / 0.791 & 79.6 / 0.773 \\
Qwen2.5-3B & 81.6 / 0.785 & \textbf{82.4 / 0.799} & 81.5 / 0.783 & 82.3 / 0.789 \\
Qwen3-4B & 82.4 / 0.802 & 85.2 / 0.823 & 83.8 / 0.816 & \textbf{84.8 / 0.820} \\
Gemma 4 E4B & 87.0 / 0.851 & 86.6 / 0.844 & \textbf{88.0 / 0.860} & 87.7 / 0.857 \\
Qwen3.5-9B & 87.1 / 0.853 & 87.4 / 0.853 & \textbf{86.9 / 0.848} & 86.8 / 0.844 \\
\bottomrule
\end{tabular}
\caption{Decoder LoRA grid, context input, 16-bit, accuracy (\%) / macro-F1 on the 1,207-row test. Bold marks the reported setting, selected on validation macro-F1.}
\label{tab:loractx}
\end{table}

\begin{table}[tb]
\centering
\scriptsize
\setlength{\tabcolsep}{3pt}
\begin{tabular}{lcccc}
\toprule
\textbf{Model} & \textbf{r8 $\alpha$16} & \textbf{r8 $\alpha$32} & \textbf{r16 $\alpha$16} & \textbf{r16 $\alpha$32} \\
\midrule
Gemma 3 270M & 70.3 / 0.631 & 74.3 / 0.699 & 71.2 / 0.656 & \textbf{74.9 / 0.707} \\
LFM2.5 350M & 73.4 / 0.704 & 70.4 / 0.679 & \textbf{74.4 / 0.715} & 73.9 / 0.711 \\
SmolLM2 360M & 72.7 / 0.680 & 73.8 / 0.696 & \textbf{74.4 / 0.687} & 74.0 / 0.690 \\
Qwen3-0.6B & 76.8 / 0.729 & \textbf{77.5 / 0.747} & 76.7 / 0.726 & 77.3 / 0.739 \\
Qwen3.5-0.8B & 76.8 / 0.702 & 77.0 / 0.703 & 77.0 / 0.706 & \textbf{78.4 / 0.723} \\
Qwen2.5-1.5B & \textbf{75.8 / 0.710} & 72.2 / 0.628 & 74.7 / 0.693 & 71.5 / 0.607 \\
Qwen3-1.7B & \textbf{79.0 / 0.752} & 79.7 / 0.767 & 79.5 / 0.759 & 79.0 / 0.757 \\
Qwen2.5-3B & 77.8 / 0.737 & 78.5 / 0.745 & 78.0 / 0.737 & \textbf{79.0 / 0.753} \\
Qwen3-4B & 82.2 / 0.795 & 80.9 / 0.780 & \textbf{81.9 / 0.795} & 81.7 / 0.787 \\
Gemma 4 E4B & \textbf{83.8 / 0.811} & 84.7 / 0.821 & 84.9 / 0.820 & 83.9 / 0.809 \\
Qwen3.5-9B & 84.8 / 0.817 & 85.2 / 0.828 & \textbf{84.7 / 0.817} & 85.2 / 0.820 \\
\bottomrule
\end{tabular}
\caption{Decoder LoRA grid, latest-only input, 16-bit, accuracy (\%) / macro-F1 on the 1,207-row test. Bold marks the reported setting, selected on validation macro-F1.}
\label{tab:loralat}
\end{table}

\paragraph{Per-tier F1 of the decision models.}
Table~\ref{tab:pertier} gives the per-tier F1 of the reported decision-model checkpoints at 16-bit and at 4-bit.
Context improves every tier for TinyJev-0.6B, Jeff, Nemotron Decision 8B, and clef-flash at 16-bit, with the largest gains on complex.

\begin{table}[tb]
\centering
\scriptsize
\setlength{\tabcolsep}{2.5pt}
\begin{tabular}{lllcccc}
\toprule
\textbf{Model} & \textbf{Input} & \textbf{Prec.} & \textbf{S} & \textbf{M} & \textbf{C} & \textbf{R} \\
\midrule
Laya & context & 16 & .594 & .750 & .602 & .532 \\
Laya & context & Q4 & .550 & .524 & .494 & .365 \\
Laya & latest & 16 & .647 & .772 & .531 & .562 \\
TinyJev & context & 16 & .778 & .861 & .789 & .747 \\
TinyJev & context & Q4 & .690 & .812 & .723 & .683 \\
TinyJev & latest & 16 & .744 & .830 & .744 & .734 \\
Jeff & context & 16 & .828 & .881 & .855 & .758 \\
Jeff & context & Q4 & .629 & .575 & .711 & .551 \\
Jeff & latest & 16 & .796 & .851 & .787 & .725 \\
Nemotron & context & 16 & .849 & .875 & .837 & .811 \\
Nemotron & context & Q4 & .835 & .868 & .836 & .778 \\
Nemotron & latest & 16 & .818 & .851 & .753 & .758 \\
clef-flash & context & 16 & .869 & .900 & .855 & .824 \\
clef-flash & context & Q4 & .869 & .891 & .838 & .798 \\
clef-flash & latest & 16 & .836 & .878 & .821 & .791 \\
\bottomrule
\end{tabular}
\caption{Per-tier F1 of the reported decision-model checkpoints (16 = 16-bit, Q4 = 4-bit).}
\label{tab:pertier}
\end{table}

\paragraph{Previous-turn input.}
Table~\ref{tab:nnfull} gives accuracy and macro-F1 of the decision models on the original test and on the \nn{} test, at 16-bit and at 4-bit.

\begin{table}[tb]
\centering
\scriptsize
\setlength{\tabcolsep}{1.9pt}
\begin{tabular}{lcccc}
\toprule
 & \multicolumn{2}{c}{\textbf{16-bit}} & \multicolumn{2}{c}{\textbf{4-bit}} \\
\cmidrule(lr){2-3} \cmidrule(lr){4-5}
\textbf{Model} & \textbf{Original} & \textbf{\nn} & \textbf{Original} & \textbf{\nn} \\
\midrule
Laya-multilingual & 67.9 / 0.620 & 42.3 / 0.335 & 51.6 / 0.483 & 44.1 / 0.320 \\
TinyJev-0.6B & 82.1 / 0.794 & 64.7 / 0.609 & 76.1 / 0.727 & 61.9 / 0.605 \\
Jeff & 85.4 / 0.831 & 77.8 / 0.740 & 61.8 / 0.616 & 59.3 / 0.599 \\
Nemotron Decision 8B & 85.7 / 0.843 & 82.4 / 0.812 & 84.6 / 0.829 & 81.2 / 0.801 \\
clef-flash & 87.9 / 0.862 & 71.4 / 0.689 & 86.9 / 0.849 & 74.8 / 0.729 \\
\bottomrule
\end{tabular}
\caption{Decision models on the original test and the \nn{} test, accuracy (\%) / macro-F1, at 16-bit and 4-bit.}
\label{tab:nnfull}
\end{table}

\paragraph{Same rows, original and previous-turn input.}
The \nn{} test keeps 1,151 of the 1,207 test rows, so Table~\ref{tab:samerow} scores the original input on exactly those rows for Jeff and clef-flash, both 16-bit context checkpoints.
On these rows the original accuracy is within 0.2 points of the full test, so the drop comes from the input and not from the dropped rows.
Single-turn rows hold only the current message in both formats, yet Jeff loses 3.7 points and clef-flash 13.1 points on them, which shows the effect of the changed template alone; the loss is larger on multi-turn rows (12.3 and 20.6 points), where the summary is also replaced by the raw turn.

\begin{table}[tb]
\centering
\scriptsize
\setlength{\tabcolsep}{2.5pt}
\begin{tabular}{lccccc}
\toprule
 & \textbf{Orig.} & \multicolumn{2}{c}{\textbf{Same 1,151 rows}} & \textbf{Single} & \textbf{Multi} \\
\cmidrule(lr){3-4}
\textbf{Model} & \textbf{1,207} & \textbf{Orig.} & \textbf{\nn} & \textbf{(611)} & \textbf{(540)} \\
\midrule
Jeff & 85.4 & 85.6 & 77.8 & 90.0 $\to$ 86.3 & 80.6 $\to$ 68.3 \\
clef-flash & 87.9 & 88.0 & 71.4 & 89.5 $\to$ 76.4 & 86.3 $\to$ 65.7 \\
\bottomrule
\end{tabular}
\caption{Accuracy (\%) of the 16-bit context checkpoints on the original input and on the \nn{} input of the same rows; the last two columns give original $\to$ \nn{} by session type.}
\label{tab:samerow}
\end{table}

\paragraph{Synthetic set.}
Table~\ref{tab:synthfull} gives accuracy and macro-F1 of the 16-bit context checkpoints on the synthetic set, and Table~\ref{tab:synthtier} the per-tier F1 of the five decision models.

\begin{table}[tb]
\centering
\scriptsize
\begin{tabular}{lcc}
\toprule
\textbf{Model} & \textbf{Accuracy} & \textbf{Macro-F1} \\
\midrule
Laya-multilingual & 38.6 & 0.368 \\
TinyJev-0.6B & 48.9 & 0.474 \\
Jeff & 53.6 & 0.527 \\
Nemotron Decision 8B & 54.8 & 0.543 \\
clef-flash & 54.6 & 0.541 \\
Gemma 3 270M & 30.2 & 0.228 \\
LFM2.5 350M & 46.7 & 0.476 \\
SmolLM2 360M & 49.4 & 0.489 \\
Qwen3-0.6B & 62.9 & 0.617 \\
Qwen3.5-0.8B & 56.1 & 0.569 \\
Qwen2.5-1.5B & 49.5 & 0.459 \\
Qwen3-1.7B & 55.4 & 0.532 \\
Qwen2.5-3B & 52.9 & 0.519 \\
Qwen3-4B & \textbf{73.5} & \textbf{0.732} \\
Gemma 4 E4B & 58.0 & 0.511 \\
Qwen3.5-9B & 68.8 & 0.691 \\
\midrule
Mean of 16 models & 53.4 & 0.517 \\
\bottomrule
\end{tabular}
\caption{Synthetic set, 6,000 rows, 16-bit context checkpoints of decoders and decision models.}
\label{tab:synthfull}
\end{table}

\begin{table}[tb]
\centering
\scriptsize
\setlength{\tabcolsep}{2.5pt}
\begin{tabular}{lcccc}
\toprule
\textbf{Model} & \textbf{Simple} & \textbf{Medium} & \textbf{Complex} & \textbf{Reasoning} \\
\midrule
Laya-multilingual & .465 / .651 & .218 / .189 & .482 / .469 & .310 / .235 \\
TinyJev-0.6B & .351 / .229 & .403 / .477 & .644 / .758 & .498 / .491 \\
Jeff & .490 / .353 & .407 / .431 & .684 / .829 & .525 / .530 \\
Nemotron Decision 8B & .502 / .364 & .476 / .531 & .662 / .737 & .533 / .558 \\
clef-flash & .495 / .355 & .467 / .524 & .666 / .749 & .538 / .557 \\
\bottomrule
\end{tabular}
\caption{Per-tier F1 / recall of five decision models on the synthetic set, 16-bit.}
\label{tab:synthtier}
\end{table}

Table~\ref{tab:synthconf} gives the confusion matrices of the same five models on the synthetic set; no output is invalid.
TinyJev-0.6B, Jeff, Nemotron Decision 8B, and clef-flash recall at most 0.36 of the simple rows and predict most of them as medium (938 to 1,137 of 1,500), and they predict complex for 658 to 732 of the 1,500 reasoning rows.
Laya-multilingual predicts simple for 2,701 of the 6,000 rows.
Per-row predictions of the decoders on this set were not kept, so only their accuracy and macro-F1 are reported.

\begin{table}[tb]
\centering
\scriptsize
\setlength{\tabcolsep}{3pt}
\begin{tabular}{llrrrr}
\toprule
\textbf{Model} & \textbf{Gold} & \textbf{S} & \textbf{M} & \textbf{C} & \textbf{R} \\
\midrule
Laya & simple & 976 & 431 & 74 & 19 \\
 & medium & 661 & 283 & 239 & 317 \\
 & complex & 482 & 229 & 704 & 85 \\
 & reasoning & 582 & 159 & 407 & 352 \\
\midrule
TinyJev & simple & 343 & 1,137 & 0 & 20 \\
 & medium & 111 & 716 & 164 & 509 \\
 & complex & 0 & 170 & 1,137 & 193 \\
 & reasoning & 1 & 30 & 732 & 737 \\
\midrule
Jeff & simple & 529 & 949 & 1 & 21 \\
 & medium & 130 & 646 & 195 & 529 \\
 & complex & 0 & 73 & 1,244 & 183 \\
 & reasoning & 0 & 6 & 699 & 795 \\
\midrule
Nemotron & simple & 546 & 938 & 0 & 16 \\
 & medium & 130 & 796 & 73 & 501 \\
 & complex & 0 & 109 & 1,106 & 285 \\
 & reasoning & 0 & 2 & 661 & 837 \\
\midrule
clef-flash & simple & 533 & 949 & 0 & 18 \\
 & medium & 122 & 786 & 94 & 498 \\
 & complex & 0 & 124 & 1,124 & 252 \\
 & reasoning & 0 & 7 & 658 & 835 \\
\bottomrule
\end{tabular}
\caption{Confusion matrices of five decision models on the 6,000-row synthetic set (1,500 rows per gold tier), 16-bit context checkpoints; columns are predicted tiers.}
\label{tab:synthconf}
\end{table}

\paragraph{Production endpoint.}
Table~\ref{tab:endpoint} gives the confusion matrix of the production endpoint on the 1,207-row test.
By session type, it scores 60.6\% / 0.589 on the 611 single-turn chat rows, 65.7\% / 0.510 on the 198 multi-turn chat rows without tools, and 58.8\% / 0.492 on the 398 multi-turn chat rows with tools.

\begin{table}[tb]
\centering
\small
\begin{tabular}{lccccc}
\toprule
\textbf{Gold $\backslash$ Pred.} & \textbf{S} & \textbf{M} & \textbf{C} & \textbf{R} & \textbf{Recall} \\
\midrule
Simple & 74 & 174 & 24 & 9 & 0.263 \\
Medium & 18 & 453 & 135 & 32 & 0.710 \\
Complex & 0 & 27 & 136 & 6 & 0.805 \\
Reasoning & 3 & 16 & 29 & 71 & 0.597 \\
\bottomrule
\end{tabular}
\caption{Production endpoint (untuned clef-flash, latest message) on the 1,207-row test; 60.8\% / 0.559.}
\label{tab:endpoint}
\end{table}

\paragraph{Turn-wise scores.}
Table~\ref{tab:turnf1} gives the per-session macro-F1 of the 16-bit context decoders, which is the slice for which the turn-wise file reports macro-F1.
Table~\ref{tab:turnq4} gives the 4-bit accuracy of every reported checkpoint on the same three session types.

\begin{table}[tb]
\centering
\scriptsize
\setlength{\tabcolsep}{3pt}
\begin{tabular}{@{}lccc@{}}
\toprule
\textbf{Model} & \textbf{Single} & \textbf{No tools} & \textbf{Tools} \\
\midrule
Gemma 3 270M & 0.779 & 0.551 & 0.602 \\
LFM2.5 350M & 0.764 & 0.649 & 0.659 \\
SmolLM2 360M & 0.750 & 0.614 & 0.638 \\
Qwen3-0.6B & 0.778 & 0.573 & 0.628 \\
Qwen3.5-0.8B & 0.804 & 0.667 & 0.683 \\
Qwen2.5-1.5B & 0.764 & 0.661 & 0.623 \\
Qwen3-1.7B & 0.830 & 0.725 & 0.721 \\
Qwen2.5-3B & 0.852 & 0.705 & 0.716 \\
Qwen3-4B & 0.836 & 0.726 & 0.802 \\
Gemma 4 E4B & 0.875 & 0.807 & 0.840 \\
Qwen3.5-9B & 0.867 & 0.788 & 0.826 \\
\bottomrule
\end{tabular}
\caption{Macro-F1 of the 16-bit context decoders by session type: single-turn chat (one user message and its reply), multi-turn chat without tools (several turns, no tool call), and multi-turn chat with tools (several turns, at least one tool call).}
\label{tab:turnf1}
\end{table}

\subsection{When the latest message is misleading}
\label{app:errors}

Table~\ref{tab:errors} shows four kinds of turn on the 1,207-row test, for the 16-bit checkpoints of Jeff, Nemotron Decision 8B, and clef-flash.
Each number is how many of those turns that checkpoint gets wrong.
A few turns fall in more than one kind, so the groups overlap.

\noindent\textbf{Short follow-up, hard task.} Several turns, at most 10 words, gold tier complex or reasoning.\\
\textbf{Depends on a tool result.} Several turns, a tool was called, at most 20 words, gold tier above simple.\\
\textbf{Long message, easy task.} At least 100 words, gold tier simple or medium.\\
\textbf{Very short, easy task.} Several turns, at most five words, gold tier simple.

The context checkpoint makes fewer mistakes where the latest message leaves out the hard part.
On short follow-ups of a hard task it cuts the wrong rows from 23 to 19 for Jeff, from 17 to 10 for Nemotron Decision 8B, and from 20 to 8 for clef-flash.
Where the turn depends on a tool result it cuts them from 53 to 31 for Jeff, from 46 to 36 for Nemotron Decision 8B, and from 49 to 24 for clef-flash.
Its effect is mixed when the length of the message is a poor clue.
On very short easy turns Jeff and clef-flash make more mistakes, from 7 to 12 and from 3 to 5, while Nemotron Decision 8B makes fewer, from 7 to 5.
On long easy messages it helps Jeff, from 16 to 11, and Nemotron Decision 8B, from 19 to 13, but not clef-flash, from 10 to 14.

\begin{table}[tb]
\centering
\scriptsize
\setlength{\tabcolsep}{3pt}
\begin{tabular}{@{}lrrrrrrr@{}}
\toprule
 & & \multicolumn{2}{c}{\textbf{Jeff}} & \multicolumn{2}{c}{\textbf{Nemotron}} & \multicolumn{2}{c}{\textbf{clef-flash}} \\
\cmidrule(lr){3-4} \cmidrule(lr){5-6} \cmidrule(lr){7-8}
\textbf{What goes wrong} & \textbf{Rows} & \textbf{Lat.} & \textbf{Ctx.} & \textbf{Lat.} & \textbf{Ctx.} & \textbf{Lat.} & \textbf{Ctx.} \\
\midrule
Short follow-up, hard task & 32 & 23 & 19 & 17 & 10 & 20 & 8 \\
Depends on a tool result & 167 & 53 & 31 & 46 & 36 & 49 & 24 \\
Long message, easy task & 128 & 16 & 11 & 19 & 13 & 10 & 14 \\
Very short, easy task & 51 & 7 & 12 & 7 & 5 & 3 & 5 \\
\bottomrule
\end{tabular}
\caption{Wrong rows of the 16-bit checkpoints (1,207-row test). Lat.: sees only the latest message. Ctx.: also sees the conversation.}
\label{tab:errors}
\end{table}

\begin{table}[tb]
\centering
\scriptsize
\setlength{\tabcolsep}{2.2pt}
\begin{tabular}{@{}lccc@{\hspace{4pt}}ccc@{}}
\toprule
 & \multicolumn{3}{c}{\textbf{Context, 4-bit}} & \multicolumn{3}{c}{\textbf{Latest-only, 4-bit}} \\
\cmidrule(lr){2-4} \cmidrule(lr){5-7}
\textbf{Model} & \textbf{Single} & \textbf{No tools} & \textbf{Tools} & \textbf{Single} & \textbf{No tools} & \textbf{Tools} \\
\midrule
Laya-multilingual & 57.0 & 49.5 & 44.5 & 61.0 & 57.6 & 51.5 \\
TinyJev-0.6B & 78.9 & 79.8 & 69.8 & 78.9 & 79.3 & 70.9 \\
Jeff & 63.2 & 67.2 & 57.0 & 52.4 & 38.9 & 46.2 \\
Nemotron Decision 8B & 85.8 & 85.9 & 82.2 & 84.5 & 84.8 & 80.2 \\
clef-flash & 88.2 & 90.9 & 82.9 & 87.9 & 84.3 & 77.6 \\
\midrule
Gemma 3 270M & 37.3 & 46.7 & 43.0 & 52.8 & 51.5 & 46.4 \\
LFM2.5 350M & 74.5 & 77.7 & 65.5 & 74.9 & 70.9 & 60.8 \\
SmolLM2 360M & 74.9 & 75.2 & 68.6 & 41.6 & 31.3 & 37.2 \\
Qwen3-0.6B & 68.7 & 73.1 & 65.5 & 76.2 & 71.6 & 62.1 \\
Qwen3.5-0.8B & 74.3 & 80.3 & 69.3 & 77.4 & 78.8 & 65.8 \\
Qwen2.5-1.5B & 78.0 & 78.1 & 75.4 & 77.0 & 79.2 & 69.3 \\
Qwen3-1.7B & 80.0 & 82.2 & 73.4 & 81.7 & 77.7 & 70.3 \\
Qwen2.5-3B & 86.6 & 81.1 & 76.1 & 84.1 & 79.7 & 72.4 \\
Qwen3-4B & 84.0 & 87.3 & 82.7 & 81.0 & 81.2 & 74.9 \\
Gemma 4 E4B & 86.1 & 82.8 & 83.7 & 84.4 & 81.3 & 75.8 \\
Qwen3.5-9B & 88.4 & 85.9 & 78.4 & 88.4 & 84.9 & 77.4 \\
\bottomrule
\end{tabular}
\caption{4-bit accuracy (\%) by session type, on the 1,207-row test. Session types: single-turn chat (one message and its reply), multi-turn chat without tools (several turns, no tool call), and multi-turn chat with tools (several turns, at least one tool call).}
\label{tab:turnq4}
\end{table}

\section{CARS Details}
\label{app:cars}

\paragraph{Properties.}
$\mathrm{CARS}_i \in [0.5, 1]$.
An exact prediction scores 1.
The worst case, reasoning predicted as simple, has $u_i = 1$ and $c_i = 0$ and scores 0.5; the largest over-route, simple predicted as reasoning, scores at least $1 - 0.4 - 0.1 = 0.5$.
Because $c_i$ is a ratio of cost differences, multiplying all prices by a constant leaves CARS unchanged.
$T_{\mathrm{in}}$ counts the previous user message, the previous reply, and the current message; router compute is excluded.

\paragraph{Worked example.}
Gold is medium ($g = 1$) and the prediction is reasoning ($p = 3$), so $u_i = 0$ and $o_i = 2/3$.
With $C(p) = \$0.30$, $C(g) = \$0.12$, $C_{\max} = \$0.50$, and $C_{\min} = \$0.05$, the cost penalty is $c_i = 0.18 / 0.45 = 0.40$, so $\mathrm{CARS}_i = 1 - 0 - 0.4 \cdot 0.667 - 0.1 \cdot 0.40 \approx 0.693$.

\paragraph{Price mapping.}
List prices in USD per million input/output tokens: simple gpt-6-luna 0.10/0.50, medium gpt-5.6-luna 0.20/1.20, complex gpt-6.1-sol 2.00/10.00, reasoning gpt-5.5 5.00/30.00.

\end{document}